\documentclass[letterpaper]{article} %

\ifdefined\aaaianonymous
    \usepackage[submission]{aaai2027}
\else
    \usepackage{aaai2027}
\fi

\usepackage[hyphens]{url}
\usepackage{graphicx}
\usepackage{natbib}   %
\usepackage{caption}
\usepackage{amsmath}
\usepackage{amssymb}
\usepackage{booktabs}
\usepackage{multirow}
\usepackage{tabularx}
\newcolumntype{R}{>{\centering\arraybackslash}X} %
\usepackage{microtype}

\usepackage[colorlinks=true,linkcolor=blue,citecolor=blue,urlcolor=blue]{hyperref}

\newcommand{\thetab}{\theta_{\mathrm{base}}}
\newcommand{\thetas}{\theta_{\mathrm{sft}}}
\newcommand{\thetasoup}{\theta_{\mathrm{soup}}}
\newcommand{\method}{DPO\textsc{-Soup}}

\title{When the Base Model Disbelieves the User:\\ The Authenticity Gap in LLM Personalization}

\author{
    Amir Eskandari,
    Farhana Zulkernine
}
\affiliations{
    Queen's University, Kingston, Ontario, Canada\\
    \{amir.eskandari, farhana.zulkernine\}@queensu.ca
}

\begin{document}
\maketitle

\begin{abstract}
Large language models (LLMs) produce generic responses by default, while personalization aims to adapt the outputs to an individual user's preferences. A user's preferred style is difficult to articulate explicitly but easier to express through preferences over candidate responses, making Direct Preference Optimization (DPO) a natural approach. However, we show that standard per-user DPO underperforms supervised fine-tuning (SFT) on four of six tasks measured by two metrics each. We trace this failure to the base model, which serves both as the policy initialization and as the frozen reference model during DPO training. The base model assigns higher likelihood to generic responses than to users' authentic responses, creating what we call the \emph{Authenticity Gap}. We hypothesize that DPO can improve its implicit reward by suppressing generic text without moving toward the target user. The limited per-user training signal is then spent there rather than on making the response more personal. Using a model fine-tuned on data pooled from other users for both initialization and reference addresses task mismatch but pulls each personalized model toward a shared average. We therefore propose \method{}, which uses a weight-space interpolation of the two in both roles. A middle setting fits the task without pulling every user toward that average. With a fixed interpolation coefficient, \method{} outperforms plain DPO on 9 of 12 task-metric evaluations and SFT on 7 of 12. It also outperforms HyPO, ORPO, and SimPO in nearly all cases. Gradient analysis and ablations explain the mechanism. The finding also holds on Llama-3 and Gemma-2.

\end{abstract}

\section{Introduction}  

Large language models (LLMs)~\citep{brown2020gpt3,openai2023gpt4,touvron2023llama1,grattafiori2024llama3} produce coherent but generic text, the same answer for everyone. Conversational agents are increasingly deployed for individual users, who differ in the style and content they expect~\citep{zhang2024personalizationsurvey}. For example, a researcher writing a paper and an older adult writing an email are both poorly served by the same default. A common approach to personalization trains a small per-user low-rank adaptation (LoRA) adapter~\citep{hu2022lora,tan2024oppu} on top of a frozen base model. This encodes the user in parameters rather than re-supplying their history in every prompt. Each user gives a small profile of past input--output pairs. Personalized LLMs then generate held-out responses in their style~\citep{salemi2023lamp,kumar2024longlamp}. For instance, in LaMP-5 title generation the model writes a paper's title from its abstract in the author's own style. A user cannot easily state what makes a title theirs, but can pick their own from a set of candidates~\citep{christiano2017preferences}. This data is naturally preference-shaped, which makes Direct Preference Optimization (DPO)~\citep{rafailov2023dpo} the natural approach. DPO trains on preference pairs: here the user's authentic response is the preferred (chosen) response and a style-agnostic generation is the dispreferred (rejected) one. We show this choice fails, explain why, and propose a fix that follows from the explanation.

\begin{figure}[t]
\includegraphics[width=\linewidth]{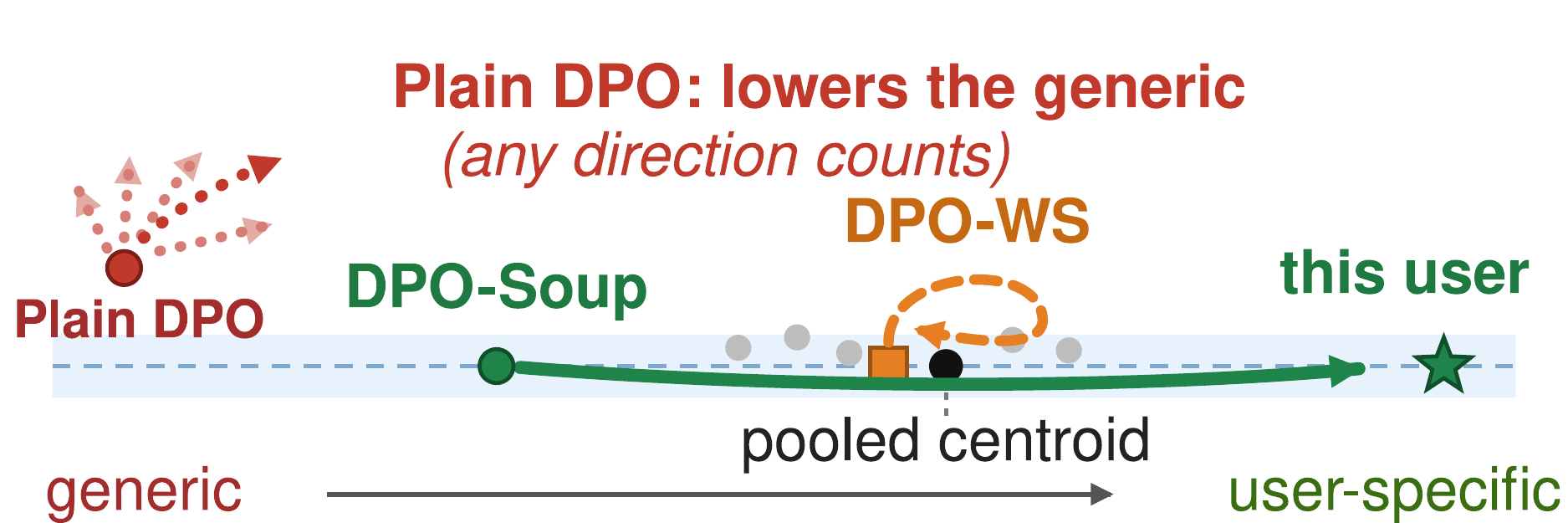}
\captionof{figure}{\textbf{The Authenticity Gap (schematic).} The three
references are the base model (plain DPO, $\alpha{=}0$), a pooled task-SFT model
(DPO-WS, $\alpha{=}1$), and their interpolation (\method{}, $\alpha{=}0.25$).
Plain DPO is rewarded for any move that lowers the generic response, so it
stays off the shaded band of task-adapted models. DPO-WS (dashed) stays near the pooled centroid. \method{} (solid) moves toward \emph{this user}.}
\label{fig:concept}
\end{figure}
Across six tasks from the LaMP and LongLaMP datasets, plain per-user DPO performs significantly worse than per-user supervised fine-tuning (SFT) on four of them. The chosen response is the user's own answer (the gold response). Since SFT trains directly on the gold response, a preference method given the same input
signal should at least match SFT. We therefore consider per-user SFT as a \emph{diagnostic floor} and try to optimize the response further by targeting the
preference setting. Deployment supplies only implicit signal, such as clicks or edits, with no user-written target to imitate, so SFT on the user's own text is not possible there. The standard remedy, warm-starting the reference from a pooled task-SFT model (DPO-WS, the usual SFT-then-DPO pipeline~\citep{rafailov2023dpo}), helps on short tasks but \emph{collapses} on long-form ones. Therefore, both standard reference choices fall short: plain DPO on most tasks, DPO-WS on long-form.

Three lines of work touch this problem but miss its core.
\emph{Likelihood-displacement} approaches show DPO can lower the chosen response's
probability, and treat this as a property of the loss to
fix~\citep{pal2024smaug,feng2024towards,razin2025displacement}.
\emph{Reference-side} approaches change the reference itself, by varying its
strength, averaging several policies, or refreshing it during
training~\citep{liu2025refpolicies,chegini2024salsa,gorbatovski2025trustregion}.
All of this assumes a data-rich global alignment regime, where a stronger
reference only helps.
\emph{Model-merging} approaches interpolate the weights of the model being
tuned~\citep{wortsman2022modelsoups,ilharco2023taskarith,rame2023rewardedsoups}.
Our setting is different: per-user and
data-scarce. We instead interpolate the model used for initialization and
reference.

\paragraph{Present work.}
The base model has never seen the user and therefore prefers generic text, which is expected. What that preference does to the per-user update is not obvious. Measured before any training, the base model scores a generic response \emph{higher} than the user's authentic one. DPO is therefore asked to promote exactly the response that the reference ranks lower. We call this the
\emph{Authenticity Gap}. The consequence is subtle: DPO can improve by making the adapter sound \emph{less generic} rather than more like \emph{this user}. We hypothesize that the limited per-user signal is then spent on what \emph{not} to sound like (Fig.~\ref{fig:concept}). The bottleneck is the base model, which serves as both the adapter's
initialization and its frozen reference. A modified loss can rescale the adapter's update, but it cannot move where the adapter starts. Adding more negatives does not help either: we test generic responses from three different LLMs, and the reference prefers every one of them to the user's own text (Fig.~\ref{fig:neg_saturation}).

If the base model is the cause,
the cure is to start from a model that already knows the task. The same model
does two jobs in DPO: the adapter's starting point and the reference it follows. The base is wrong for both jobs. The pooled SFT model (DPO-WS) has
the opposite problem. It pulls every user toward an average of \emph{everyone
else's} style. We therefore build the model that sits \emph{between} them,
$\thetasoup = (1{-}\alpha)\,\thetab + \alpha\,\thetas$, where $\alpha$ slides
the model from plain DPO ($\alpha{=}0$) to DPO-WS ($\alpha{=}1$). A
setting in the middle starts the adapter on the task and lifts DPO to
the SFT floor. Our contributions are as follows.

\begin{itemize}

\item We name and measure the \emph{Authenticity Gap}: a base reference
spends the per-user signal on the generic response, and a fully task-adapted
one collapses on long-form. Both failures arise from the model used for initialization and
reference.

\item We propose \method{}, which interpolates between the base and task-SFT models by a single weight $\alpha$ and uses the result for both initialization and reference. The \emph{interior} of that
range dominates both endpoints and lifts DPO above the SFT floor. At a fixed task-agnostic $\alpha{=}0.25$, \method{} beats plain DPO on 9 of 12 task-metric cells and the SFT floor on 7 of 12. It also outperforms HyPO, ORPO, and SimPO.

\item We test the finding on a second Llama base and a cross-family Gemma-2 base, and the broad claim transfers. In the deployment case with only implicit signal and no user-written response, \method{} beats plain per-user DPO.

\end{itemize}
\section{Related Work}\label{sec:related}

LaMP~\citep{salemi2023lamp}
defines a profile-based protocol. We adopt its user-based split. LongLaMP~\citep{kumar2024longlamp} extends it to
long-form generation, where output-level style is harder to capture.
Other work personalizes through the prompt~\citep{liu2025personaplug} or at
the decoding stage~\citep{bu2025cope}. Some methods actively query users to
compare responses and learn their preferences~\citep{oh2025ample}. We instead
attach a per-user LoRA adapter~\citep{hu2022lora,zhong2021useradapter} and
train it with DPO.

\paragraph{The DPO reference policy.} DPO \citep{rafailov2023dpo} scores every response against a frozen reference model $\pi_{\text{ref}}$. In practice, the reference is simply the model available before DPO begins. \citet{liu2025refpolicies} find that a stronger reference helps only when it stays close to the model being tuned.
SALSA~\citep{chegini2024salsa} instead sets $\pi_{\text{ref}}$ to a soup of
fine-tuned policies and shows it helps global alignment. Trust-region
DPO~\citep{gorbatovski2025trustregion} and Pre-DPO~\citep{pan2025predpo}
refresh or reuse the reference during training. Hybrid-DPO~\citep{yuan2026hypo}
clips the reference margin at zero: on pairs where the reference prefers the
rejected response, it drops the reference and optimizes the absolute margin. In our setting that is most pairs, so it is nearly reference-free. Reference-free
objectives~\citep{hong2024orpo,meng2024simpo} remove the reference outright. Neither rescues per-user DPO: both change how pairs are scored, not where the adapter starts.

\paragraph{Weight-space interpolation and merging.} Linear interpolating of
fine-tuned weights is a simple mechanism. Model
soups~\citep{wortsman2022modelsoups} average the weights of models fine-tuned from the same initialization, and task arithmetic~\citep{ilharco2023taskarith} adds or negates the weight change from a fine-tune to edit model behavior. Rewarded soups~\citep{rame2023rewardedsoups} and Personalized Soups~\citep{jang2023ppdpo} merge reward- or personality-conditioned policies. For personalization, HYDRA~\citep{zhuang2024hydra} splits user behavior into shared and personal components. Adaptive preference arithmetic~\citep{nie2025adapa} combines preference-specific weight changes to
track a user's shifting preferences. In all of these the merged weights become the \emph{policy}. We interpolate the model that serves as \emph{both} the initialization and the reference.

\section{Method}
\label{sec:method}

\begin{figure*}[t!]
\centering
\includegraphics[width=\textwidth]{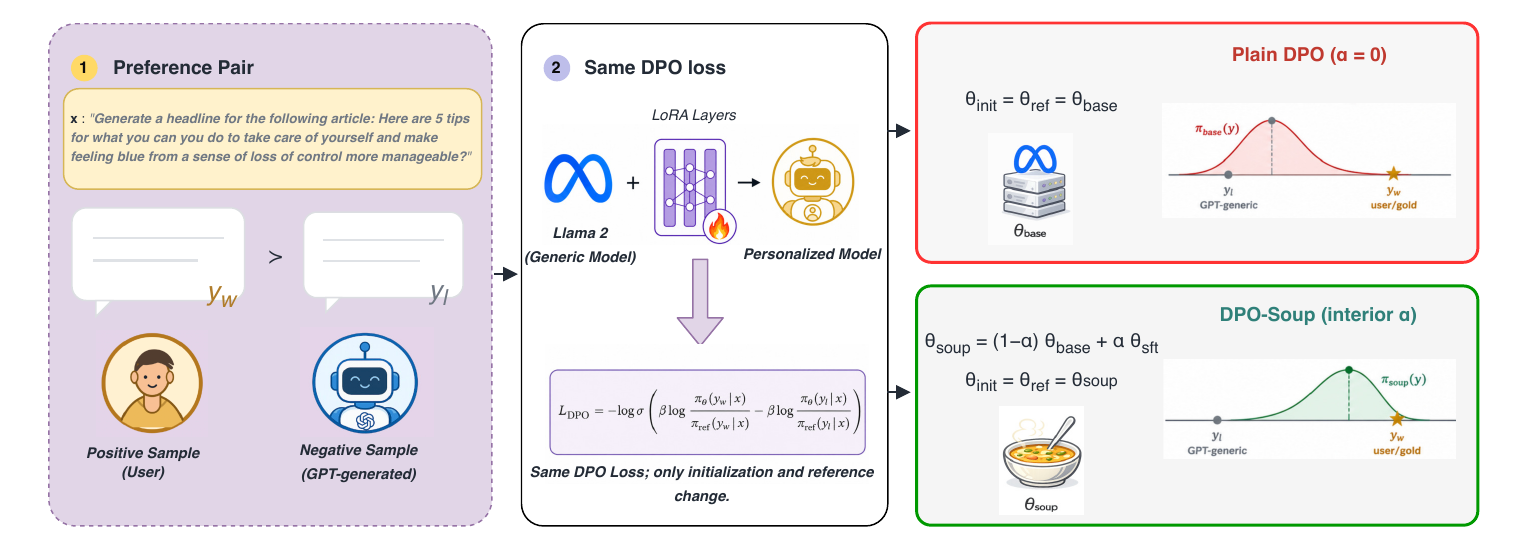}
\caption{\textbf{\method{} overview.} From a preference pair (the user's
authentic response over a generic one), a per-user LoRA adapter is trained with
the \emph{same} DPO loss (Eq.~\ref{eq:dpo}). Only the reference and
initialization change, and they are always the same model: the base $\thetab$
for plain DPO ($\alpha{=}0$), the soup $\thetasoup$ for \method{}
(Eq.~\ref{eq:soup}).}
\label{fig:framework}
\end{figure*}

\paragraph{Setup.} Each user $i$ has a profile
$\mathcal{P}_i = \{(x_i^k, y_i^k)\}_{k=1}^{n_i}$ of $n_i$ past input--output
pairs and a held-out test input
$x_i^\star$. The goal is to
predict $y_i^\star$ in the user's style. We attach a per-user LoRA
adapter~\citep{hu2022lora} $\phi_i$ to a frozen language model and train
it only on $\mathcal{P}_i$. Profiles are small and heavy-tailed, so each adapter is trained on very little data.

\paragraph{DPO recap.} DPO~\citep{rafailov2023dpo} learns from preferences
without a separate reward model unlike PPO-style reinforcement learning from
human feedback (RLHF)~\citep{ouyang2022instructgpt}.
It scores each response by how much more
likely it is under the model being trained than under the frozen reference
$\pi_{\text{ref}}$. Training then pushes the chosen response's score above
the rejected one's. For a
chosen/rejected pair $(y_w, y_l)$ (subscripts $w$ and $l$ for the winning and
losing response, respectively) at prompt $x$, the loss is
\begin{equation}
\label{eq:dpo}
\mathcal{L}_{\text{DPO}}
\!=\! -\log\sigma\!\Big(
\beta \log \tfrac{\pi_\phi(y_w\mid x)}{\pi_{\text{ref}}(y_w\mid x)}
\!-\! \beta \log \tfrac{\pi_\phi(y_l\mid x)}{\pi_{\text{ref}}(y_l\mid x)}
\!\Big).
\end{equation}

Here $\sigma$ is the logistic sigmoid and $\beta$ is the temperature that scales the implicit reward (the strength of the KL pull toward $\pi_{\text{ref}}$). We unpack the gradient structure of this loss in the Analysis section. In the per-user setting we follow standard practice~\citep{li2024personalizeddpo}: for each
$(x_i^k, y_i^k)\!\in\!\mathcal{P}_i$ the chosen response is the user's
authentic $y_i^k$ and the rejected response $\bar{y}_i^k$ is a
style-agnostic generation for $x_i^k$ produced once by a frozen
instruction model. The learned policy $\pi_\phi$ attaches the per-user adapter $\phi_i$ to a frozen model. In plain per-user DPO that model and the reference are both the base
($\pi_{\text{ref}}{=}\pi_{\mathrm{base}}$). \method{} changes exactly that.

\paragraph{\method{}.} We set both the DPO reference and the per-user
initialization to a weight-space interpolation between the base LLM and a
pooled task-SFT model:
\begin{equation}
\label{eq:soup}
\thetasoup \;=\; (1-\alpha)\,\thetab + \alpha\,\thetas,
\qquad \alpha\in[0,1].
\end{equation}

Here $\thetab$ is the base model and $\thetas$ is a pooled task-SFT model.
The pooled model is trained once per task on a separate cohort of
\texttt{train}-split users, disjoint from the evaluation cohort by the
user-based split. Figure~\ref{fig:framework} shows the pipeline. This follows
the standard SFT-then-DPO pipeline~\citep{rafailov2023dpo}.
At step~0 the policy therefore equals its
reference, so the pull toward the reference is a pull toward the adapter's
own starting point. The change is one
line: replace the reference and initialization with $\thetasoup$.

\paragraph{$\alpha$ semantics.} At $\alpha{=}0$, $\thetasoup{=}\thetab$ and
\method{} is plain per-user DPO. At $\alpha{=}1$, $\thetasoup{=}\thetas$ and
it is DPO-WS. $\alpha$ thus lets us turn each reference failure mode on and
off and locate it on one axis. Interior $\alpha$ sets how much task
knowledge the reference carries. Small $\alpha$ leaves the adapter free to
move toward the user but makes it relearn the task. Large $\alpha$ delivers
the task but pulls every user toward a shared style.

\paragraph{Why linear interpolation?} $\thetas$ is a fine-tune version of $\thetab$. Averaging weights can give a broken model. We sweep $\alpha$ and find no such failure on any task (Appendix~\ref{app:lmc}). A linear merge therefore
already gives coherent models~\citep{wortsman2022modelsoups,ilharco2023taskarith}. It also keeps $\alpha$ a single interpretable mixing weight.

\section{Experiments}
\label{sec:experiments}

\paragraph{Tasks.} We evaluate on three short-form LaMP
tasks~\citep{salemi2023lamp} (LaMP-4 news headlines, LaMP-5 scholarly
titles, LaMP-7 tweet paraphrasing) and three long-form LongLaMP
tasks~\citep{kumar2024longlamp}: abstract, topic, and review generation. We use the official user-based split of each benchmark (LaMP \texttt{dev}; LongLaMP \texttt{test}), which partitions users across train/test so no
user is shared. Each held-out user contributes one query and gold target, with their remaining items as profile. We sample
$N_{\text{eval}}{=}200$ users per task with seed 42. The same cohort is
reused across every method in our primary comparison, so wins are not
driven by user-mix variance. Median per-user profile sizes are 105/72/12 on LaMP-4/5/7 and 49/96/120 on LongLaMP abstract/topic/review.

\paragraph{Baselines.} We compare against (i) non-personalized prompting
of the base model, (ii) two retrieval-augmented baselines
(BM25~\citep{robertson2009bm25} and
Contriever~\citep{izacard2022contriever}, $k{=}2$ as
in~\citealt{salemi2023lamp}), (iii) StyleVector~\citep{zhu2024stylevec}
activation steering, (iv) per-user SFT LoRA, (v) plain per-user DPO,
(vi) HyPO~\citep{yuan2026hypo}, plain per-user DPO with their clipped
reference margin at its released settings ($\gamma{=}0$, $\tau{=}0.1$),
(vii) ORPO~\citep{hong2024orpo} and (viii) SimPO~\citep{meng2024simpo},
reference-free objectives at their released settings for our base family
($\lambda{=}0.2$; $\beta{=}2.5$, $\gamma{=}1.375$), and
(ix) DPO-WS (DPO with a pooled task-SFT reference and initialization,
$\alpha{=}1$). \method{} is evaluated at
$\alpha\in\{0.10,0.25,0.50,0.75,0.90\}$. The
$\alpha{=}0.10/0.75/0.90$ cells use $N_{\text{eval}}{=}50$ users (the first 50
of the same seed-42 cohort) to keep compute tractable (a sweep extension, not
part of the primary 200-user comparison). All headline comparisons and confidence intervals (CIs) fix a single task-agnostic
$\alpha{=}0.25$, untuned per task, so the reported \method{}
numbers are a conservative lower bound on a tuned deployment. A disjoint
held-out protocol for choosing $\alpha$ supports this (Appendix~\ref{app:alpha_heldout}).

\paragraph{Training details.} The base model is Llama-2-7B-chat
\citep{touvron2023llama2} in 8-bit with greedy decoding throughout (per-task
generation caps in Appendix~\ref{app:rejsrc}). Per-user
adapters are LoRA rank-8 (scaling factor $16$, dropout $0.05$) on $W_q,W_v$.
The pooled SFT model $\thetas$ uses rank-16 (scaling factor $32$).
Per-user DPO and SFT both use $3$ epochs at learning rate
$5{\times}10^{-5}$ and $2{\times}10^{-4}$ respectively, batch $1$ with
gradient accumulation $4$. DPO uses $\beta{=}0.1$. The rejected response
$\bar{y}$ is generated once per profile pair by gpt-3.5-turbo with a
fixed style-agnostic prompt and cached. The pooled SFT model $\thetas$
is trained per task on $N_{\text{pool}}{=}200$ users drawn from a
disjoint cohort (we ablate $N_{\text{pool}}\in\{50,200,1000\}$ in
the Analysis section). Outputs are scored with
ROUGE-L~\citep{lin2004rouge} and METEOR~\citep{banerjee2005meteor}.

\begin{table*}[t]
\centering
\small
\setlength{\tabcolsep}{4pt}
\begin{tabular*}{\textwidth}{@{\extracolsep{\fill}}l*{12}{c}}
\toprule
& \multicolumn{2}{c}{\textbf{LaMP-4}} & \multicolumn{2}{c}{\textbf{LaMP-5}}
& \multicolumn{2}{c}{\textbf{LaMP-7}} & \multicolumn{2}{c}{\textbf{Abstract}}
& \multicolumn{2}{c}{\textbf{Topic}} & \multicolumn{2}{c}{\textbf{Review}} \\
\cmidrule(lr){2-3}\cmidrule(lr){4-5}\cmidrule(lr){6-7}
\cmidrule(lr){8-9}\cmidrule(lr){10-11}\cmidrule(lr){12-13}
\textbf{Method} & R-L & MET & R-L & MET & R-L & MET & R-L & MET & R-L & MET & R-L & MET \\
\midrule
Non-personalized        & .091 & .082 & .220 & .274 & .274 & .249 & .203 & .268 & .133 & .169 & .151 & .175 \\
BM25 RAG                & .097 & .098 & .192 & \underline{.290} & .246 & .256 & .202 & .273 & .128 & .171 & .150 & .176 \\
Contriever RAG          & .101 & .100 & .196 & .281 & .247 & .255 & .195 & .272 & .130 & .171 & .153 & .178 \\
StyleVector             & .095 & .085 & .215 & .272 & .273 & .247 & .203 & .272 & .130 & .166 & .153 & .174 \\
SFT LoRA                & \textbf{.113} & \textbf{.118} & .223 & \textbf{.299} & .305 & .286 & .205 & .253 & .131 & .165 & \underline{.158} & \underline{.179} \\
\midrule
DPO (plain, $\alpha{=}0$) & .090 & .074 & .189 & .226 & .285 & .267 & .204 & \textbf{.275} & .132 & \underline{.173} & .155 & .176 \\
HyPO                      & .090 & .074 & .182 & .209 & .289 & .267 & .186 & .248 & .132 & .172 & .151 & .174 \\
ORPO                      & .101 & .098 & .212 & .258 & .286 & .265 & \underline{.207} & .268 & .133 & .172 & .152 & .174 \\
SimPO                     & .090 & .068 & .185 & .215 & .284 & .266 & .198 & .263 & \underline{.135} & .170 & .152 & .176 \\
DPO-WS ($\alpha{=}1$)     & \underline{.103} & .114 & .210 & .267 & \underline{.318} & \textbf{.310} & .185 & .207 & .119 & .104 & .145 & .137 \\
\method{} $\alpha{=}0.25$ & .101 & .082 & \textbf{.278} & .263 & \underline{.318} & .302 & \textbf{.213} & \underline{.274} & \textbf{.139} & \textbf{.184} & .157 & \textbf{.180} \\
\method{} $\alpha{=}0.50$ & .102 & \underline{.114} & \underline{.252} & .270 & \textbf{.338} & \underline{.308} & .203 & .241 & .133 & .155 & \textbf{.160} & .167 \\
\bottomrule
\end{tabular*}
\caption{Main results on the same $N_{\text{eval}}{=}200$ cohort
(seed 42). Top block: non-DPO baselines; bottom block: the DPO family.
R-L = ROUGE-L, MET = METEOR; bold/underline = best/second-best
per column. SFT LoRA is the diagnostic \emph{floor}.}
\label{tab:main}
\end{table*}

\paragraph{Main results.} Table~\ref{tab:main} shows three things. First,
\emph{plain DPO does not reach the SFT floor}: it is significantly below
per-user SFT on 4/6 tasks (user-level paired bootstrap, B$=$10{,}000) and never
significantly above it on ROUGE-L. The loss-side variant HyPO tracks plain DPO and is
significantly below SFT on 9 of 12 cells, so the deficit is not repaired in the
loss. Four other loss-side fixes, DPOP~\citep{pal2024smaug}, SPPO~\citep{wu2025sppo}, APO~\citep{doosterlinck2025apo}, and RPO~\citep{pang2024rpo}, do not consistently improve on plain DPO either (Appendix~\ref{app:objectives}). This under-performance, even against SFT, is consistent with a
base model that disbelieves the user, which we analyze in the Analysis section. Second, \emph{DPO-WS helps short tasks but collapses
on long-form}. On short-form LaMP-7 it gains $+11\%$ ROUGE-L ($.318$ vs.\ $.285$).
On long-form it drops $-25\%$ METEOR on abstract ($.207$ vs.\ $.275$) and
$-40\%$ on topic ($.104$ vs.\ $.173$). Third, \emph{an interior reference dominates both endpoints}: an
intermediate $\alpha$ closes both failures and lifts DPO above the
floor. At fixed $\alpha{=}0.25$, \method{} beats or ties both endpoints on 5/6
ROUGE-L cells (all but LaMP-4, Table~\ref{tab:ci}). \method{} also beats HyPO
and SimPO on all 12 task-metric cells and ORPO on 10 out of 12.

\paragraph{Statistical significance.} Table~\ref{tab:ci} reports user-level
paired bootstrap (B$=$10{,}000) 95\% CIs for the
differences underlying Table~\ref{tab:main}, for \method{} $\alpha{=}0.25$
against each standard endpoint and the SFT floor. Against plain DPO, \method{} has a CI strictly
above zero on 9 of 12 task$\times$metric cells and is never significantly worse
(the three ties are LaMP-4 METEOR, abstract METEOR, and review ROUGE-L). Against DPO-WS, \method{} wins on all six LongLaMP cells and on LaMP-5 ROUGE-L
(CI-significant). It loses only on LaMP-4 METEOR.
Against the SFT floor itself, \method{} is significantly \emph{above} on 7 of
12 cells and at parity on both Review cells. It stays significantly below only
on LaMP-4 and on LaMP-5 METEOR.

\begin{table}[t]
\centering
\small
\setlength{\tabcolsep}{2pt}
\begin{tabularx}{\linewidth}{lRRRRRR}
\toprule
& \multicolumn{2}{c}{vs.\ DPO} & \multicolumn{2}{c}{vs.\ DPO-WS} & \multicolumn{2}{c}{vs.\ SFT} \\
\cmidrule(lr){2-3}\cmidrule(lr){4-5}\cmidrule(lr){6-7}
Task & $\Delta$ R-L & $\Delta$ MET & $\Delta$ R-L & $\Delta$ MET & $\Delta$ R-L & $\Delta$ MET \\
\midrule
LaMP-4            & +.011$^\star$ & +.008 & $-$.003 & $-$.032$^\star$ & $-$.012$^\star$ & $-$.037$^\star$ \\
LaMP-5            & +.089$^\star$ & +.037$^\star$ & +.068$^\star$ & $-$.004 & +.055$^\star$ & $-$.036$^\star$ \\
LaMP-7            & +.033$^\star$ & +.035$^\star$ & +.000 & $-$.008 & +.013$^\star$ & +.017$^\star$ \\
Abstract          & +.009$^\star$ & $-$.001 & +.028$^\star$ & +.067$^\star$ & +.008$^\star$ & +.021$^\star$ \\
Topic             & +.006$^\star$ & +.011$^\star$ & +.020$^\star$ & +.079$^\star$ & +.008$^\star$ & +.019$^\star$ \\
Review            & +.002 & +.004$^\star$ & +.012$^\star$ & +.043$^\star$ & $-$.002 & +.001 \\
\bottomrule
\end{tabularx}
\caption{User-level paired bootstrap (B$=$10{,}000) of \method{} $\alpha{=}0.25$
minus each endpoint and the SFT floor, $N_{\text{eval}}{=}200$. $^\star$ = 95\%
CI excludes 0 (positive = significant win, negative = significant loss).}
\label{tab:ci}
\end{table}

\paragraph{Not a $\beta$ artefact.} Re-tuning plain DPO's $\beta$ does not
close the gap: sweeping $\beta\!\in\!\{0.01,0.05,0.1,0.5\}$ on the two
worst-gap tasks, the best DPO row still trails \method{} on both
(Appendix~\ref{app:beta}).

\begin{figure}[t]
\centering
\includegraphics[width=\linewidth]{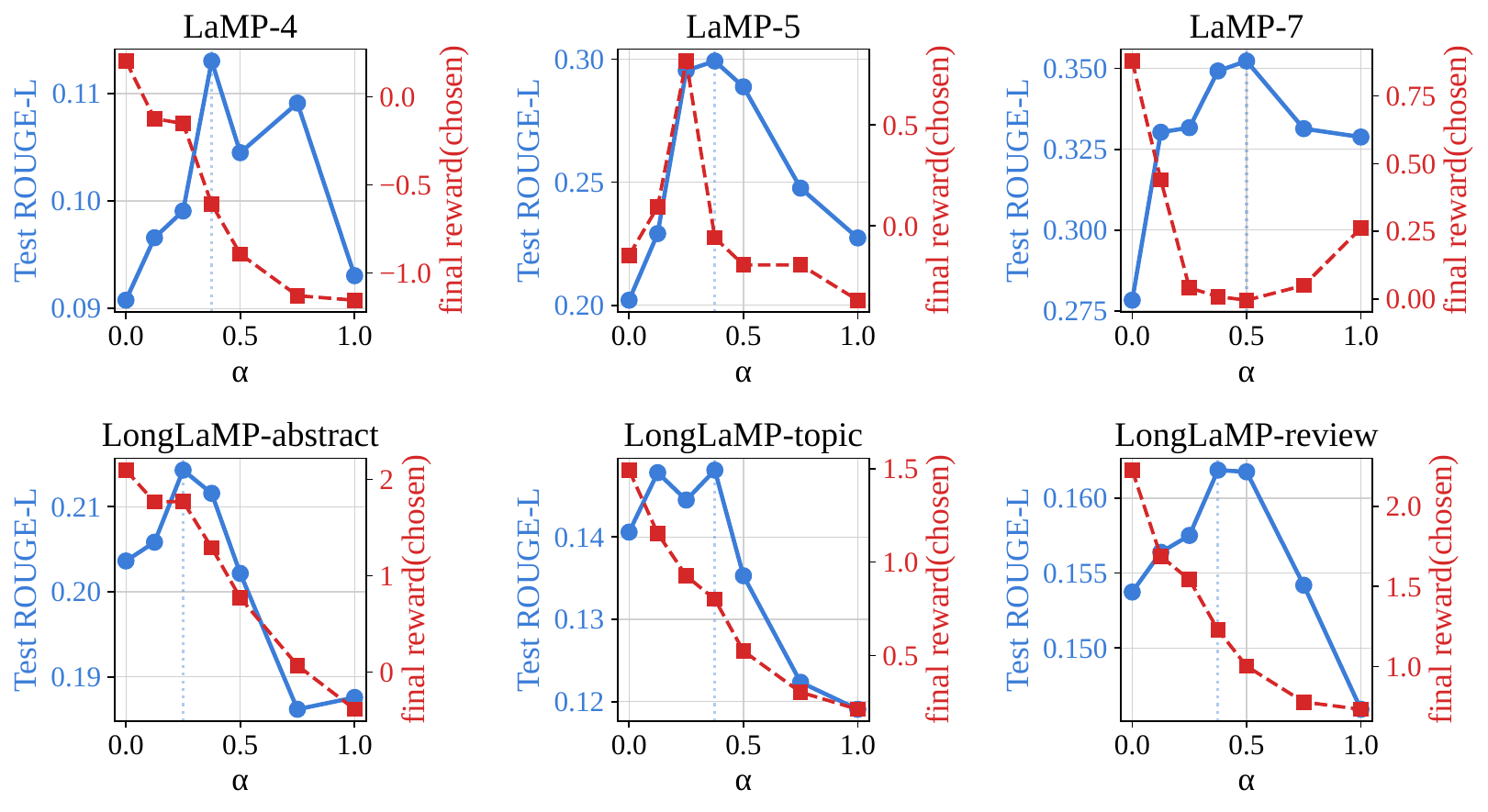}
\caption{$\alpha$-sweep across the six tasks (50-user slice, seven
$\alpha$ values; $\alpha{=}0$ is plain DPO, $\alpha{=}1$ is DPO-WS).
Blue (left axis): test ROUGE-L. Red (right axis): the final training-time
reward on the chosen response. All six tasks peak at an interior $\alpha$.
This reward broadly shrinks in $\alpha$ in every panel.}
\label{fig:alpha_sweep}
\end{figure}

\paragraph{$\alpha$ regime: the optimum is interior.} On the four
$\alpha\!\in\!\{0,0.25,0.5,1\}$ evaluated at full $N_{\text{eval}}{=}200$
(Table~\ref{tab:main}), the
per-task best-performing $\alpha^\star$ lies \emph{significantly} between the
endpoints on all five tasks that separate from the non-personalized baseline
(LaMP-5/7 and the three LongLaMP tasks). Both standard references, plain DPO
($\alpha{=}0$) and DPO-WS ($\alpha{=}1$), are dominated. The exception is
LaMP-4, where SFT dominates the DPO family and the curve is flat. A finer
$\alpha$-sweep on a 50-user slice (Figure~\ref{fig:alpha_sweep}) shows the same
pattern: all six tasks peak at an interior $\alpha$. A high training reward does not mean better personalization: it marks
a weak reference, and is largest where ROUGE-L is lowest. This is because
the reward is measured against the reference,
$\beta\log[\pi_\phi(y_w)/\pi_{\text{ref}}(y_w)]$, so a stronger reference raises
the denominator and leaves less reward as $\alpha$ grows. METEOR follows the same pattern.

\paragraph{Pool-size robustness.} \method{}'s gains over DPO-WS are stable across $N_{\text{pool}}\!\in\!\{50,200,1000\}$ and \emph{widen} as DPO-WS over-constrains with larger pools (Table~\ref{tab:pool}). DPO-WS degrades on Topic and Review as the pool grows and its pooled reference becomes more generic. \method{} stays flat to within $\pm.01$ METEOR.

\begin{table}[t]
\centering
\small
\begin{tabularx}{\linewidth}{lRRRRRR}
\toprule
& \multicolumn{2}{c}{Abstract} & \multicolumn{2}{c}{Topic} & \multicolumn{2}{c}{Review} \\
\cmidrule(lr){2-3}\cmidrule(lr){4-5}\cmidrule(lr){6-7}
$N_{\text{pool}}$ & WS & Soup & WS & Soup & WS & Soup \\
\midrule
50    & .204 & \textbf{.275} & .128 & \textbf{.193} & .169 & \textbf{.182} \\
200   & .207 & \textbf{.274} & .104 & \textbf{.194} & .137 & \textbf{.180} \\
1000  & .203 & \textbf{.268} & .105 & \textbf{.190} & .123 & \textbf{.180} \\
\bottomrule
\end{tabularx}
\caption{METEOR on LongLaMP for \method{} and DPO-WS across pool sizes. DPO-WS
degrades on long-form tasks as $N_{\text{pool}}$ grows. \method{} stays flat.}
\label{tab:pool}
\end{table}

\section{Analysis}

\label{sec:analysis}
\begin{figure}[t]
\centering
\includegraphics[width=\linewidth]{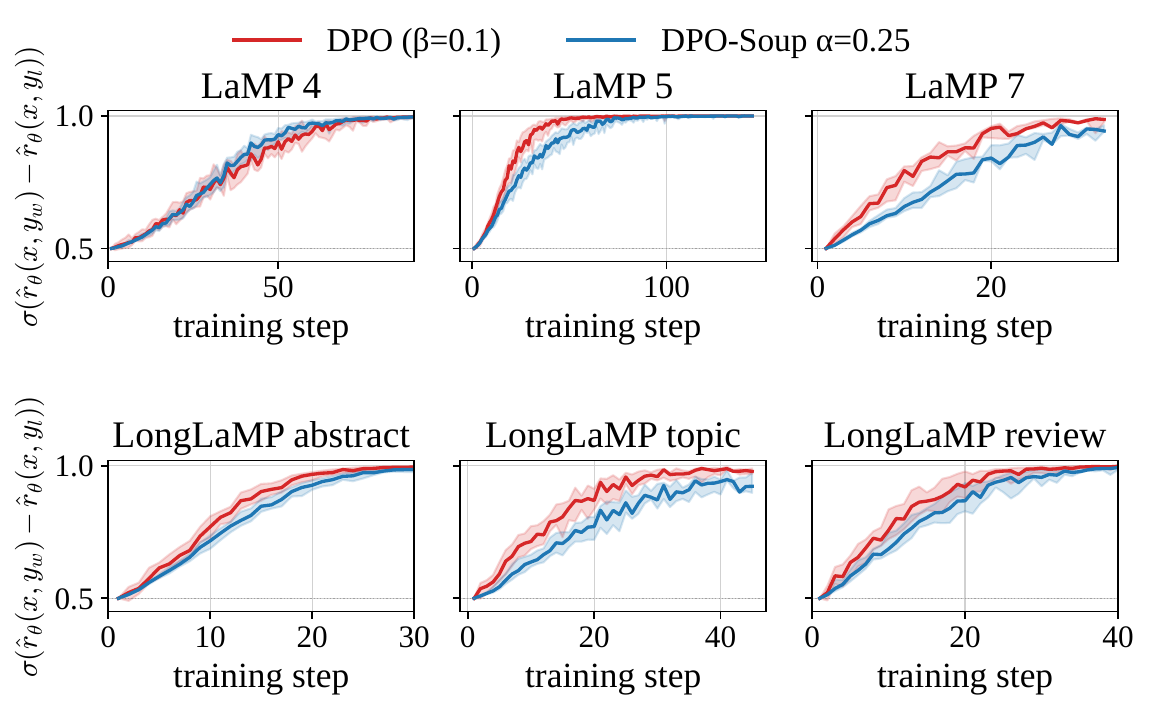}
\caption{Margin sigmoid $\sigma(m)$ vs.\ per-user training step (median
across users; band = 25--75\% IQR; steps with $\geq 5$ contributing users).
Plain DPO leaves the high-curvature band $\sigma(m)\!\in\![0.3,0.7]$ within
about ten steps on four of six tasks and saturates at $\sigma(m)\!\approx\!1$.
\method{} ($\alpha{=}0.25$) stays in the band longer on five of six.}
\label{fig:sigma_curvature}
\end{figure}

\paragraph{Mechanism overview.} DPO improves the model one step at a
time. Each step has a \emph{direction} (which way it moves the model) and a
\emph{strength} (how hard it pushes). In the DPO loss function, the reference term controls
only the strength of each step. The direction is set by where the policy \emph{starts},
and in our setup the reference is also the initialization, so choosing a
reference chooses the starting point too. The reference therefore matters
through two things: where the first step starts and how long the steps
keep helping. We show this with two equations, then trace it across $\alpha$
and measure it directly.

\paragraph{Gradient and curvature.} The quantity inside the sigmoid of
Eq.~\ref{eq:dpo} is the usual DPO reward margin
$m=\beta\big[\log\tfrac{\pi_\phi(y_w\mid x)}{\pi_{\text{ref}}(y_w\mid x)}-\log\tfrac{\pi_\phi(y_l\mid x)}{\pi_{\text{ref}}(y_l\mid x)}\big]$.
It is positive when the policy ranks the chosen response above the rejected one
relative to the reference and $0$ when the policy equals its reference.
Differentiating the DPO loss $\mathcal{L}_{\text{DPO}}=-\log\sigma(m)$
(reference frozen) gives:
\begin{equation}
\label{eq:grad_body}
\nabla_\phi \mathcal{L}_{\text{DPO}}
= -\,\underbrace{\sigma(-m)}_{\text{gate}}\,\beta\,\nabla_\phi h_\phi,
\quad
h_\phi=\log\tfrac{\pi_\phi(y_w)}{\pi_\phi(y_l)} .
\end{equation}
The direction comes from $\nabla_\phi h_\phi$. It raises the user's answer relative to the
generic one. The reference shows up only in the term $\sigma(-m)$. It scales
each pair's step without turning it. How sharply a step
\emph{focuses} on the user-vs-generic contrast
$g=\beta[\nabla_\phi\log\pi_\phi(y_w)-\nabla_\phi\log\pi_\phi(y_l)]$ is set by the
second derivative,
\begin{equation}
\label{eq:hess_body}
\nabla^2_\phi \mathcal{L}_{\text{DPO}}
= \underbrace{\sigma(m)\big(1-\sigma(m)\big)}_{\text{concentration factor}}
  \,g\,g^\top \;-\; \sigma(-m)\,\beta\,\nabla^2_\phi h_\phi,
\end{equation}
where the coefficient on $g\,g^\top$, the concentration factor
$\sigma(m)(1{-}\sigma(m))$, acts as a window. It is the slope of
the sigmoid. This is largest in the middle (at $m{=}0$, value $\tfrac14$) and
shrinks to zero at the ends. So the window is widest at the start and closes as
training grows the margin $|m|$. While it is open, each step lifts the user's answer further above the generic one. Once the margin separates, the window shuts and later steps stop helping. A good reference then differs from a
bad one in two ways: \emph{where} it starts the adapter
(the sign of $g_0$, Eq.~\ref{eq:g0}) and \emph{how long} the window stays
open. Appendix~\ref{app:gradient} derives and discusses both terms.
\begin{figure}[t]
\centering
\includegraphics[width=\linewidth]{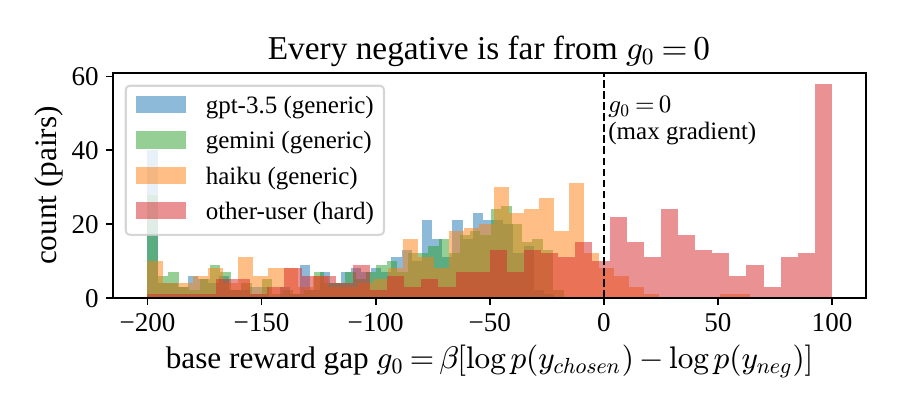}
\caption{Base reward gap $g_0$ \eqref{eq:g0} per rejected-response type
($378$ profile pairs, $50$ LongLaMP-review users). The three generic negatives
pile up at $g_0\ll0$ (the Authenticity Gap). The other-user ``hard'' negative
sits above zero. Per token, $g_0$ stays negative for $91$ to $100\%$ of
pairs on five of six tasks (Appendix~\ref{app:authgap}).}
\label{fig:neg_saturation}
\end{figure}

\paragraph{The base reward gap is backwards.} DPO rewards raising the user's answer and lowering the generic one
\emph{relative to the reference}. But at the first step the model is the
reference, so the margin starts at $m{=}0$. What matters instead is where that
model already places its probability, which we measure with the
\emph{base reward gap}
\begin{equation}
\label{eq:g0}
g_0 \;=\; \beta\big[\log \pi_{\mathrm{base}}(y_w\mid x)-\log
\pi_{\mathrm{base}}(y_{\mathrm{neg}}\mid x)\big].
\end{equation}
This is a fact about the base \emph{model}. A margin of $m{=}0$ only means the
window is fully open. Although $g_0$ appears nowhere in
Eq.~\ref{eq:grad_body} and does not turn the gradient, it locates the
\emph{start} where $\nabla_\phi h_\phi$ is evaluated. With $g_0\ll0$ the starting model puts its
probability on the generic response. Our hypothesis is that the margin then grows cheapest by pushing
that mass down, and nothing in the loss forces movement toward the user.

Measured for four kinds of rejected response
(Figure~\ref{fig:neg_saturation}), $g_0$ is backwards. All three generic
answers sit far below zero ($g_0$ from $-50$ to $-78$): the base model
rates a generic answer as \emph{more} likely than the user's own, the
\emph{Authenticity Gap}. Only another user's answer sits above zero,
and such a pair saturates within a few steps and stops contributing
(Appendix~\ref{app:gradient}). Training then takes the cheap route. On four of six tasks it
pushes the generic response down further than it moves the user's own
(Appendix~\ref{app:traces}). This is why the starting model (not the loss) is the problem, and why adding more generic answers does not help. They all share the same backwards $g_0$. The fix is a reference that already knows the task, which is the same as changing where the model starts. 

\begin{figure}[t]
\centering
\includegraphics[width=\linewidth]{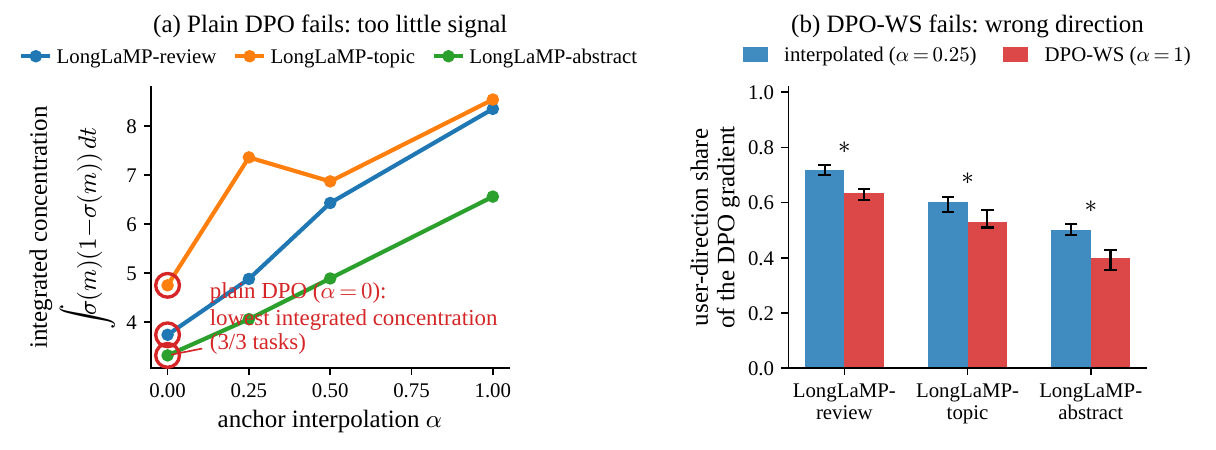}
\caption{The two standard references fail for opposite gradient reasons.
(a)~Concentration $\sigma(m)(1{-}\sigma(m))$ summed over training steps $t$
vs.\ $\alpha$: plain DPO ($\alpha{=}0$) is lowest on all three long-form tasks. (b)~User-direction share of the update, $\alpha{=}0.25$ vs.\ DPO-WS: DPO-WS is
significantly lower.}
\label{fig:failure_modes}
\end{figure}

\paragraph{Why a middle $\alpha$ works.}
Every reference starts at $m{=}0$, where the window in Eq.~\ref{eq:hess_body}
is fully open. What $\alpha$
changes is the model that step starts from and how fast the window then
closes. At $\alpha{=}0$
the base model prefers the generic answer to the user's ($g_0<0$). The model
can then improve simply by pushing the generic answer down, without ever moving toward
the user. Pushing a response down is cheaper than learning to produce
one~\citep{feng2024towards}. The window shuts inside the first ten steps on most tasks, a small
fraction of training (Fig.~\ref{fig:sigma_curvature}). Later steps then stop
helping, so what signal there was went into suppressing the generic answer.
At $\alpha{=}1$ the reference already carries the task and what the users
share. The adapter barely moves the user's text above it. The margin stays
small and the window stays open longest, but its outputs become similar
across users. A middle $\alpha$ gets both right. It starts
the adapter on the task and keeps the window open longer than the base does.
This is the interior optimum reported in the Experiments section
(Table~\ref{tab:main}, Fig.~\ref{fig:alpha_sweep}). It also fits the length
pattern, where the best $\alpha$ falls as outputs get longer. \method{} is a one-shot trust-region
DPO~\citep{gorbatovski2025trustregion}. One good reference picked up front
keeps the window open without moving the reference during training.

\paragraph{How the two endpoints fail.} The two standard references
waste the limited per-user signal for opposite reasons, both visible on real training
runs (Fig.~\ref{fig:failure_modes}). Plain DPO ($\alpha{=}0$) has the lowest total window area
on all three long-form tasks (panel a), leaving too little signal to learn
the user. DPO-WS ($\alpha{=}1$) keeps the window open but spends less of each update on the user.
To show this we ask how much of each step actually moves toward the user. We
split the update $\delta=\nabla_\phi\mathcal{L}_{\text{DPO}}$ into a part along the
user direction $\hat u\propto\nabla_\phi\log\pi_\phi(y_w)$ and a part along the
generic direction $\hat v\propto\nabla_\phi\log\pi_\phi(y_l)$ from
\eqref{eq:grad_body}. The \emph{user share} is the fraction along $\hat u$,
$|\langle \delta,\hat u\rangle|/(|\langle \delta,\hat u\rangle|+|\langle \delta,\hat v\rangle|)$
(Appendix~\ref{app:traces}). DPO-WS has a significantly lower user share on every task (panel b). Its
outputs are also similar across users (Appendix~\ref{app:diversity}). At the end of training, the user's
own text is more likely under \method{} than under plain DPO on every task. Plain DPO still ends with the larger
margin on five of six tasks. It wins the DPO objective and loses the user. In
short: the base reference pushes
too weakly, the pooled reference pulls every user toward similar text, and a middle
one avoids
both.

\paragraph{Initialization vs.\ reference.}
\method{} uses $\thetasoup$ for both jobs: where the model starts and what it is
kept close to. We test which one matters by splitting them at $\alpha{=}0.25$,
$N_{\text{eval}}{=}200$: \emph{initonly} starts from $\thetasoup$ but keeps the
base as reference. \emph{Refonly} does the reverse. Table~\ref{tab:ref_vs_init}
shows the initialization matters more than the reference: \emph{initonly}
matches full \method{} to within $\pm.001$ ROUGE-L, while \emph{refonly}
recovers about $30\%$. So the soup mainly helps
by starting the model on the task. We still use $\thetasoup$ for both, because splitting them
re-opens a gap at step~0 that DPO assumes is closed. Appendix~\ref{app:matched} tests what per-user DPO adds beyond this start, against per-user SFT from the same checkpoint.

\begin{table}[t]
\centering
\small
\setlength{\tabcolsep}{4pt}
\begin{tabular}{lcccc}
\toprule
& \multicolumn{2}{c}{LaMP-7} & \multicolumn{2}{c}{LongLaMP-topic} \\
\cmidrule(lr){2-3}\cmidrule(lr){4-5}
Setting (init, ref) & R-L & MET & R-L & MET \\
\midrule
DPO\quad (base, base)              & .285 & .267 & .132 & .173 \\
refonly (base, $\thetasoup$)       & .297 & .272 & .135 & .175 \\
initonly ($\thetasoup$, base)      & \textbf{.319} & .301 & .138 & .182 \\
\method{} ($\thetasoup$, $\thetasoup$) & .318 & \textbf{.302} & \textbf{.139} & \textbf{.184} \\
\bottomrule
\end{tabular}
\caption{Decoupling the two roles of $\thetasoup$ at $\alpha{=}0.25$,
$N_{\text{eval}}{=}200$. The initialization axis carries more than the reference axis.}
\label{tab:ref_vs_init}
\end{table}

\paragraph{Deployment: learning from implicit feedback.} In practice the most
common setting has a preference signal (clicks, edits, thumbs) but no
text written by the user. Per-user SFT could then only imitate a preferred
candidate, not the user's own writing, while DPO uses the preference directly. We test this with a stylometric proxy: on the two long-form tasks we
build preference pairs in which \emph{both} chosen and rejected are base-model
candidates, ranked only by how much each sounds like the user (a LUAR authorship
embedding over the user's past writing~\citep{rivera2021luar}).
Table~\ref{tab:implicit} shows \method{}
($\alpha{=}0.25$) still beats plain DPO on all four task$\times$metric cells,
significantly on three. So the interior-reference advantage holds even when the
chosen response is a model output picked by such a proxy rather than the
user's gold text. \method{} helps precisely in the regime where no user-written
target exists.

\begin{table}[t]
\centering
\small
\setlength{\tabcolsep}{2pt}
\begin{tabular}{llccc}
\toprule
Task & Metric & DPO & \method{} & $\Delta$~[95\% CI] \\
\midrule
\multirow{2}{*}{Topic}
 & R-L & .1327 & \textbf{.1390} & $+.0063^\star$~[$+.0041,+.0086$] \\
 & MET & .1691 & \textbf{.1808} & $+.0117^\star$~[$+.0074,+.0161$] \\
\midrule
\multirow{2}{*}{Review}
 & R-L & .1525 & \textbf{.1566} & $+.0041^\star$~[$+.0017,+.0066$] \\
 & MET & .1743 & \textbf{.1764} & $+.0021$\phantom{$^\star$}~[$-.0014,+.0056$] \\
\bottomrule
\end{tabular}
\caption{Implicit-feedback regime ($N_{\text{eval}}{=}200$, seed 42):
\method{} ($\alpha{=}0.25$) vs.\ plain DPO when both responses are base-model
candidates ranked by an authorship embedding, with \emph{no user-written target}. $\Delta$ is \method{}$-$DPO with
user-level paired bootstrap (B$=$10{,}000); $^\star$ = CI excludes 0.
Full construction in Appendix~\ref{app:implicit}.}
\label{tab:implicit}
\end{table}

\paragraph{Generalization across base families.} To test whether \method{}'s advantage holds beyond Llama-2, we evaluate on a \emph{different-family} base. On Gemma-2-9B-it~\citep{team2024gemma2}, we run the full five-method comparison across the three long-form tasks at $N_{\text{eval}}{=}200$. The interior-optimum pattern repeats (Table~\ref{tab:gemma2_main}). On a second same-family base (Llama-3.1-8B-Instruct, Appendix~\ref{app:llama3}) the interior
optimum wins on review and holds on topic.

\begin{table}[t]
\centering
\small
\setlength{\tabcolsep}{4pt}
\begin{tabular}{l ccc}
\toprule
Method & Abstract & Topic & Review \\
\midrule
SFT (floor)               & \textbf{.245} & .118 & .142 \\
DPO ($\alpha{=}0$)        & .212 & \underline{.131} & .146 \\
DPO-WS ($\alpha{=}1$)     & .221 & .117 & .147 \\
\method{} $\alpha{=}0.25$ & \underline{.242} & \textbf{.137} & \underline{.153} \\
\method{} $\alpha{=}0.5$  & .236 & .122 & \textbf{.155} \\
\bottomrule
\end{tabular}
\caption{Cross-family check on Gemma-2-9B-it (ROUGE-L,
$N_{\text{eval}}{=}200$). Bold/underline = best/second-best per task. The
interior \method{} reference beats both endpoints on all three tasks. DPO-WS
collapses to worst on topic ($.117$). Single-seed point estimates, read as
direction.}
\label{tab:gemma2_main}
\end{table}

\paragraph{Robustness.} The ranking is stable across training seeds
(three seeds on the two main long-form tasks with $\sigma\!\leq\!.002$
presented in Appendix~\ref{app:seeds}), pool sizes (Table~\ref{tab:pool}), and
the rejected-response source (Appendix~\ref{app:rejsrc}). An embedding-based metric
reproduces the long-form ranking. It scores \method{} ahead of DPO-WS by
$.04$ to $.14$ cosine similarity (Appendix~\ref{app:embedding}). Two further results test the
over-constraining claim directly. For the users it handles worst (the bottom
10\%), DPO-WS has the lowest ROUGE-L on every long-form task, while \method{}
wins a per-user majority (Appendix~\ref{app:worst}). The gain is therefore not a few large
wins masking losses. A second check measures variety without gold text, as the share of distinct word pairs. DPO-WS
has the lowest share on every task. Its outputs collapse
into near-identical templates across users (Appendix~\ref{app:diversity}).

\section{Conclusion}
\label{sec:conclusion}

We documented the \emph{Authenticity Gap} in per-user preference
optimization: the base policy prefers generic responses to users' authentic
ones. Our hypothesis is that, starting from this model, DPO grows its margin cheapest by suppressing
the generic response. The bottleneck is the model used for both
initialization and reference. \method{} interpolates between the base and task-SFT models by one scalar
$\alpha$ and uses the result for both jobs. The initialization carries more of
the gain than the reference (Table~\ref{tab:ref_vs_init}). The interior of
that range is where
per-user DPO works. It lifts DPO above the SFT floor: from
significantly below on 4/6 tasks to significantly above on 7 of 12
task$\times$metric cells at fixed $\alpha{=}0.25$. It also outperforms the
HyPO, ORPO, and SimPO baselines. In practice, a fixed interior $\alpha{=}0.25$ is a strong task-agnostic
default.

\paragraph{Limitations and future work.}
The best interior $\alpha$ varies with the base model and task, so we report a
single fixed default. Our metrics are automatic proxies (n-gram overlap and
embedding similarity), and the implicit-feedback experiment uses a stylometric
proxy for preferences. Our comparison to SFT
is diagnostic rather than competitive. Where gold targets exist, per-user SFT
is a simpler option. As future work, we plan a user study in which people
supply real preferences and judge whether outputs sound like their own writing.

\section{Acknowledgement}
This work was undertaken thanks in part to funding from the Connected Minds program, supported by the Canada First Research Excellence Fund, grant \#CFREF-2022-00010, and the New Frontiers in Research Fund, grant \#NFRFE-2022-00197.

\bibliography{references}

\begin{thebibliography}{47}
\providecommand{\natexlab}[1]{#1}

\bibitem[{Achiam et~al.(2023)Achiam, Adler, Agarwal, Ahmad, Akkaya, Aleman,
  Almeida, Altenschmidt, Altman, Anadkat et~al.}]{openai2023gpt4}
Achiam, J.; Adler, S.; Agarwal, S.; Ahmad, L.; Akkaya, I.; Aleman, F.~L.;
  Almeida, D.; Altenschmidt, J.; Altman, S.; Anadkat, S.; et~al. 2023.
\newblock Gpt-4 technical report.
\newblock \emph{arXiv preprint arXiv:2303.08774}.

\bibitem[{Banerjee and Lavie(2005)}]{banerjee2005meteor}
Banerjee, S.; and Lavie, A. 2005.
\newblock METEOR: An automatic metric for MT evaluation with improved
  correlation with human judgments.
\newblock In \emph{Proceedings of the acl workshop on intrinsic and extrinsic
  evaluation measures for machine translation and/or summarization}, 65--72.

\bibitem[{Brown et~al.(2020)Brown, Mann, Ryder, Subbiah, Kaplan, Dhariwal,
  Neelakantan, Shyam, Sastry, Askell et~al.}]{brown2020gpt3}
Brown, T.; Mann, B.; Ryder, N.; Subbiah, M.; Kaplan, J.~D.; Dhariwal, P.;
  Neelakantan, A.; Shyam, P.; Sastry, G.; Askell, A.; et~al. 2020.
\newblock Language models are few-shot learners.
\newblock \emph{Advances in neural information processing systems}, 33:
  1877--1901.

\bibitem[{Bu et~al.(2025)Bu, Jung, Kang, and Kim}]{bu2025cope}
Bu, H.; Jung, C.; Kang, M.; and Kim, J. 2025.
\newblock Personalized llm decoding via contrasting personal preference.
\newblock In \emph{Proceedings of the 2025 Conference on Empirical Methods in
  Natural Language Processing}, 33946--33966.

\bibitem[{Chegini et~al.(2024)Chegini, Kazemi, Mirzadeh, Yin, Horton, Nabi,
  Farajtabar, and Alizadeh}]{chegini2024salsa}
Chegini, A.; Kazemi, H.; Mirzadeh, I.; Yin, D.; Horton, M.; Nabi, M.;
  Farajtabar, M.; and Alizadeh, K. 2024.
\newblock Salsa: Soup-based alignment learning for stronger adaptation in rlhf.
\newblock \emph{arXiv preprint arXiv:2411.01798}.

\bibitem[{Christiano et~al.(2017)Christiano, Leike, Brown, Martic, Legg, and
  Amodei}]{christiano2017preferences}
Christiano, P.~F.; Leike, J.; Brown, T.; Martic, M.; Legg, S.; and Amodei, D.
  2017.
\newblock Deep reinforcement learning from human preferences.
\newblock \emph{Advances in neural information processing systems}, 30.

\bibitem[{D'Oosterlinck et~al.(2025)D'Oosterlinck, Xu, Develder, Demeester,
  Singh, Potts, Kiela, and Mehri}]{doosterlinck2025apo}
D'Oosterlinck, K.; Xu, W.; Develder, C.; Demeester, T.; Singh, A.; Potts, C.;
  Kiela, D.; and Mehri, S. 2025.
\newblock Anchored preference optimization and contrastive revisions:
  Addressing underspecification in alignment.
\newblock \emph{Transactions of the Association for Computational Linguistics},
  13: 442--460.

\bibitem[{Feng et~al.(2024)Feng, Qin, Huang, Zhang, and Lei}]{feng2024towards}
Feng, D.; Qin, B.; Huang, C.; Zhang, Z.; and Lei, W. 2024.
\newblock Towards analyzing and understanding the limitations of dpo: A
  theoretical perspective.

\bibitem[{Gorbatovski et~al.(2025)Gorbatovski, Shaposhnikov, Malakhov,
  Surnachev, Aksenov, Maksimov, Balagansky, and
  Gavrilov}]{gorbatovski2025trustregion}
Gorbatovski, A.; Shaposhnikov, B.; Malakhov, A.; Surnachev, N.; Aksenov, Y.;
  Maksimov, I.; Balagansky, N.; and Gavrilov, D. 2025.
\newblock Learn your reference model for real good alignment.
\newblock In \emph{International Conference on Learning Representations},
  volume 2025, 59414--59451.

\bibitem[{Grattafiori et~al.(2024)Grattafiori, Dubey, Jauhri, Pandey, Kadian,
  Al-Dahle, Letman, Mathur, Schelten, Vaughan et~al.}]{grattafiori2024llama3}
Grattafiori, A.; Dubey, A.; Jauhri, A.; Pandey, A.; Kadian, A.; Al-Dahle, A.;
  Letman, A.; Mathur, A.; Schelten, A.; Vaughan, A.; et~al. 2024.
\newblock The llama 3 herd of models.
\newblock \emph{arXiv preprint arXiv:2407.21783}.

\bibitem[{Hong, Lee, and Thorne(2024)}]{hong2024orpo}
Hong, J.; Lee, N.; and Thorne, J. 2024.
\newblock {ORPO}: Monolithic preference optimization without reference model.
\newblock In \emph{Proceedings of the 2024 Conference on Empirical Methods in
  Natural Language Processing}, 11170--11189.

\bibitem[{Hu et~al.(2022)Hu, Shen, Wallis, Allen-Zhu, Li, Wang, Wang, Chen
  et~al.}]{hu2022lora}
Hu, E.~J.; Shen, Y.; Wallis, P.; Allen-Zhu, Z.; Li, Y.; Wang, S.; Wang, L.;
  Chen, W.; et~al. 2022.
\newblock Lora: Low-rank adaptation of large language models.
\newblock volume~1, 3.

\bibitem[{Ilharco et~al.(2022)Ilharco, Ribeiro, Wortsman, Gururangan, Schmidt,
  Hajishirzi, and Farhadi}]{ilharco2023taskarith}
Ilharco, G.; Ribeiro, M.~T.; Wortsman, M.; Gururangan, S.; Schmidt, L.;
  Hajishirzi, H.; and Farhadi, A. 2022.
\newblock Editing models with task arithmetic.

\bibitem[{Izacard et~al.(2021)Izacard, Caron, Hosseini, Riedel, Bojanowski,
  Joulin, and Grave}]{izacard2022contriever}
Izacard, G.; Caron, M.; Hosseini, L.; Riedel, S.; Bojanowski, P.; Joulin, A.;
  and Grave, E. 2021.
\newblock Unsupervised dense information retrieval with contrastive learning.
\newblock \emph{arXiv preprint arXiv:2112.09118}.

\bibitem[{Jang et~al.(2023)Jang, Kim, Lin, Wang, Hessel, Zettlemoyer,
  Hajishirzi, Choi, and Ammanabrolu}]{jang2023ppdpo}
Jang, J.; Kim, S.; Lin, B.~Y.; Wang, Y.; Hessel, J.; Zettlemoyer, L.;
  Hajishirzi, H.; Choi, Y.; and Ammanabrolu, P. 2023.
\newblock Personalized soups: Personalized large language model alignment via
  post-hoc parameter merging.
\newblock \emph{arXiv preprint arXiv:2310.11564}.

\bibitem[{Kumar et~al.(2024)Kumar, Viswanathan, Yerra, Salemi, Rossi,
  Dernoncourt, Deilamsalehy, Chen, Zhang, Agarwal et~al.}]{kumar2024longlamp}
Kumar, I.; Viswanathan, S.; Yerra, S.; Salemi, A.; Rossi, R.~A.; Dernoncourt,
  F.; Deilamsalehy, H.; Chen, X.; Zhang, R.; Agarwal, S.; et~al. 2024.
\newblock Longlamp: A benchmark for personalized long-form text generation.
\newblock \emph{arXiv preprint arXiv:2407.11016}.

\bibitem[{Li et~al.(2024)Li, Zhou, Lipton, and Leqi}]{li2024personalizeddpo}
Li, X.; Zhou, R.; Lipton, Z.~C.; and Leqi, L. 2024.
\newblock Personalized language modeling from personalized human feedback.

\bibitem[{Lin(2004)}]{lin2004rouge}
Lin, C.-Y. 2004.
\newblock Rouge: A package for automatic evaluation of summaries.
\newblock In \emph{Text summarization branches out}, 74--81.

\bibitem[{Liu et~al.(2025)Liu, Zhu, Wang, Wei, Min, Lu, Wang, Yin, and
  Dou}]{liu2025personaplug}
Liu, J.; Zhu, Y.; Wang, S.; Wei, X.; Min, E.; Lu, Y.; Wang, S.; Yin, D.; and
  Dou, Z. 2025.
\newblock Llms+ persona-plug= personalized llms.
\newblock In \emph{Proceedings of the 63rd Annual Meeting of the Association
  for Computational Linguistics (Volume 1: Long Papers)}, 9373--9385.

\bibitem[{Liu, Liu, and Cohan(2025)}]{liu2025refpolicies}
Liu, Y.; Liu, P.; and Cohan, A. 2025.
\newblock Understanding reference policies in direct preference optimization.
\newblock In \emph{Findings of the Association for Computational Linguistics:
  NAACL 2025}, 8022--8037.

\bibitem[{Meng, Xia, and Chen(2024)}]{meng2024simpo}
Meng, Y.; Xia, M.; and Chen, D. 2024.
\newblock {SimPO}: Simple preference optimization with a reference-free reward.
\newblock \emph{Advances in Neural Information Processing Systems}, 37:
  124198--124235.

\bibitem[{Nie et~al.(2026)Nie, Wang, Zhou, Pan, Yao, and Wang}]{nie2025adapa}
Nie, H.; Wang, Y.; Zhou, M.; Pan, F.; Yao, Q.; and Wang, Z. 2026.
\newblock Adaptive Preference Arithmetic: A Personalized Agent with Adaptive
  Preference Arithmetic for Dynamic Preference Modeling.
\newblock \emph{Advances in Neural Information Processing Systems}, 38:
  104064--104089.

\bibitem[{Oh, Lee, and Ok(2025)}]{oh2025ample}
Oh, M.; Lee, S.; and Ok, J. 2025.
\newblock Comparison-based Active Preference Learning for Multi-dimensional
  Personalization.
\newblock 33145--33166.

\bibitem[{Ouyang et~al.(2022)Ouyang, Wu, Jiang, Almeida, Wainwright, Mishkin,
  Zhang, Agarwal, Slama, Ray et~al.}]{ouyang2022instructgpt}
Ouyang, L.; Wu, J.; Jiang, X.; Almeida, D.; Wainwright, C.; Mishkin, P.; Zhang,
  C.; Agarwal, S.; Slama, K.; Ray, A.; et~al. 2022.
\newblock Training language models to follow instructions with human feedback.
\newblock volume~35, 27730--27744.

\bibitem[{Pal et~al.(2024)Pal, Karkhanis, Dooley, Roberts, Naidu, and
  White}]{pal2024smaug}
Pal, A.; Karkhanis, D.; Dooley, S.; Roberts, M.; Naidu, S.; and White, C. 2024.
\newblock Smaug: Fixing failure modes of preference optimisation with
  dpo-positive.

\bibitem[{Pan et~al.(2026)Pan, Shen, Huang, Zhou, and Zhang}]{pan2025predpo}
Pan, J.; Shen, W.; Huang, S.; Zhou, Q.; and Zhang, Y. 2026.
\newblock Pre-dpo: Improving data utilization in direct preference optimization
  using a guiding reference model.
\newblock 40(38): 32646--32654.

\bibitem[{Pang et~al.(2024)Pang, Yuan, Cho, He, Sukhbaatar, and
  Weston}]{pang2024rpo}
Pang, R.~Y.; Yuan, W.; Cho, K.; He, H.; Sukhbaatar, S.; and Weston, J. 2024.
\newblock Iterative reasoning preference optimization.
\newblock volume~37, 116617--116637.

\bibitem[{Rafailov et~al.(2023)Rafailov, Sharma, Mitchell, Manning, Ermon, and
  Finn}]{rafailov2023dpo}
Rafailov, R.; Sharma, A.; Mitchell, E.; Manning, C.~D.; Ermon, S.; and Finn, C.
  2023.
\newblock Direct preference optimization: Your language model is secretly a
  reward model.
\newblock volume~36, 53728--53741.

\bibitem[{Rame et~al.(2023)Rame, Couairon, Dancette, Gaya, Shukor, Soulier, and
  Cord}]{rame2023rewardedsoups}
Rame, A.; Couairon, G.; Dancette, C.; Gaya, J.-B.; Shukor, M.; Soulier, L.; and
  Cord, M. 2023.
\newblock Rewarded soups: towards pareto-optimal alignment by interpolating
  weights fine-tuned on diverse rewards.
\newblock volume~36, 71095--71134.

\bibitem[{Razin et~al.(2025)Razin, Malladi, Bhaskar, Chen, Arora, and
  Hanin}]{razin2025displacement}
Razin, N.; Malladi, S.; Bhaskar, A.; Chen, D.; Arora, S.; and Hanin, B. 2025.
\newblock Unintentional unalignment: Likelihood displacement in direct
  preference optimization.
\newblock In \emph{International Conference on Learning Representations},
  volume 2025, 24791--24834.

\bibitem[{Reimers and Gurevych(2019)}]{reimers2019sentencebert}
Reimers, N.; and Gurevych, I. 2019.
\newblock Sentence-bert: Sentence embeddings using siamese bert-networks.
\newblock In \emph{Proceedings of the 2019 conference on empirical methods in
  natural language processing and the 9th international joint conference on
  natural language processing (EMNLP-IJCNLP)}, 3982--3992.

\bibitem[{Rivera-Soto et~al.(2021)Rivera-Soto, Miano, Ordonez, Chen, Khan,
  Bishop, and Andrews}]{rivera2021luar}
Rivera-Soto, R.~A.; Miano, O.~E.; Ordonez, J.; Chen, B.~Y.; Khan, A.; Bishop,
  M.; and Andrews, N. 2021.
\newblock Learning universal authorship representations.
\newblock In \emph{Proceedings of the 2021 Conference on Empirical Methods in
  Natural Language Processing}, 913--919.

\bibitem[{Robertson and Zaragoza(2009)}]{robertson2009bm25}
Robertson, S.; and Zaragoza, H. 2009.
\newblock The probabilistic relevance framework: BM25 and beyond.
\newblock 4.

\bibitem[{Salemi et~al.(2024)Salemi, Mysore, Bendersky, and
  Zamani}]{salemi2023lamp}
Salemi, A.; Mysore, S.; Bendersky, M.; and Zamani, H. 2024.
\newblock Lamp: When large language models meet personalization.
\newblock 7370--7392.

\bibitem[{Song et~al.(2020)Song, Tan, Qin, Lu, and Liu}]{song2020mpnet}
Song, K.; Tan, X.; Qin, T.; Lu, J.; and Liu, T.-Y. 2020.
\newblock Mpnet: Masked and permuted pre-training for language understanding.
\newblock volume~33, 16857--16867.

\bibitem[{Tan et~al.(2024)Tan, Zeng, Tian, Liu, Yin, and Jiang}]{tan2024oppu}
Tan, Z.; Zeng, Q.; Tian, Y.; Liu, Z.; Yin, B.; and Jiang, M. 2024.
\newblock Democratizing large language models via personalized
  parameter-efficient fine-tuning.
\newblock In \emph{Proceedings of the 2024 Conference on Empirical Methods in
  Natural Language Processing}, 6476--6491.

\bibitem[{Team et~al.(2024)Team, Riviere, Pathak, Sessa, Hardin, Bhupatiraju,
  Hussenot, Mesnard, Shahriari, Ram{\'e} et~al.}]{team2024gemma2}
Team, G.; Riviere, M.; Pathak, S.; Sessa, P.~G.; Hardin, C.; Bhupatiraju, S.;
  Hussenot, L.; Mesnard, T.; Shahriari, B.; Ram{\'e}, A.; et~al. 2024.
\newblock Gemma 2: Improving open language models at a practical size.
\newblock \emph{arXiv preprint arXiv:2408.00118}.

\bibitem[{Touvron et~al.(2023{\natexlab{a}})Touvron, Lavril, Izacard, Martinet,
  Lachaux, Lacroix, Rozière, Goyal, Hambro, Azhar, Rodriguez, Joulin, Grave,
  and Lample}]{touvron2023llama1}
Touvron, H.; Lavril, T.; Izacard, G.; Martinet, X.; Lachaux, M.-A.; Lacroix,
  T.; Rozière, B.; Goyal, N.; Hambro, E.; Azhar, F.; Rodriguez, A.; Joulin,
  A.; Grave, E.; and Lample, G. 2023{\natexlab{a}}.
\newblock LLaMA: Open and Efficient Foundation Language Models.
\newblock arXiv:2302.13971.

\bibitem[{Touvron et~al.(2023{\natexlab{b}})Touvron, Martin, Stone, Albert,
  Almahairi, Babaei, Bashlykov, Batra, Bhargava, Bhosale
  et~al.}]{touvron2023llama2}
Touvron, H.; Martin, L.; Stone, K.; Albert, P.; Almahairi, A.; Babaei, Y.;
  Bashlykov, N.; Batra, S.; Bhargava, P.; Bhosale, S.; et~al.
  2023{\natexlab{b}}.
\newblock Llama 2: Open foundation and fine-tuned chat models.
\newblock \emph{arXiv preprint arXiv:2307.09288}.

\bibitem[{Wang et~al.(2020)Wang, Wei, Dong, Bao, Yang, and
  Zhou}]{wang2020minilm}
Wang, W.; Wei, F.; Dong, L.; Bao, H.; Yang, N.; and Zhou, M. 2020.
\newblock Minilm: Deep self-attention distillation for task-agnostic
  compression of pre-trained transformers.
\newblock volume~33, 5776--5788.

\bibitem[{Wortsman et~al.(2022)Wortsman, Ilharco, Gadre, Roelofs,
  Gontijo-Lopes, Morcos, Namkoong, Farhadi, Carmon, Kornblith
  et~al.}]{wortsman2022modelsoups}
Wortsman, M.; Ilharco, G.; Gadre, S.~Y.; Roelofs, R.; Gontijo-Lopes, R.;
  Morcos, A.~S.; Namkoong, H.; Farhadi, A.; Carmon, Y.; Kornblith, S.; et~al.
  2022.
\newblock Model soups: averaging weights of multiple fine-tuned models improves
  accuracy without increasing inference time.
\newblock In \emph{International conference on machine learning}, 23965--23998.
  PMLR.

\bibitem[{Wu et~al.(2025)Wu, Sun, Hughes, Ji, Yang, and Gu}]{wu2025sppo}
Wu, Y.; Sun, Z.; Hughes, R.; Ji, K.; Yang, Y.; and Gu, Q. 2025.
\newblock Self-play preference optimization for language model alignment.
\newblock In \emph{International Conference on Learning Representations},
  volume 2025, 91558--91582.

\bibitem[{Yuan et~al.(2026)Yuan, Yu, Zheng, Feng, Wang, Tsang, and
  Liu}]{yuan2026hypo}
Yuan, S.; Yu, X.; Zheng, J.; Feng, L.; Wang, D.; Tsang, I.; and Liu, T. 2026.
\newblock Mitigating Mismatch within Reference-based Preference Optimization.
\newblock In \emph{The Fourteenth International Conference on Learning
  Representations}.

\bibitem[{Zhang et~al.(2025)Zhang, Liu, Wang, Liu, Wu, Wang, and
  Chua}]{zhu2024stylevec}
Zhang, J.; Liu, Y.; Wang, W.; Liu, Q.; Wu, S.; Wang, L.; and Chua, T.-S. 2025.
\newblock Personalized text generation with contrastive activation steering.

\bibitem[{Zhang et~al.(2024)Zhang, Rossi, Kveton, Shao, Yang, Zamani,
  Dernoncourt, Barrow, Yu, Kim et~al.}]{zhang2024personalizationsurvey}
Zhang, Z.; Rossi, R.~A.; Kveton, B.; Shao, Y.; Yang, D.; Zamani, H.;
  Dernoncourt, F.; Barrow, J.; Yu, T.; Kim, S.; et~al. 2024.
\newblock Personalization of large language models: A survey.
\newblock \emph{arXiv preprint arXiv:2411.00027}.

\bibitem[{Zhong et~al.(2021)Zhong, Tang, Wang, Yin, and
  Duan}]{zhong2021useradapter}
Zhong, W.; Tang, D.; Wang, J.; Yin, J.; and Duan, N. 2021.
\newblock UserAdapter: Few-shot user learning in sentiment analysis.
\newblock In \emph{Findings of the Association for Computational Linguistics:
  ACL-IJCNLP 2021}, 1484--1488.

\bibitem[{Zhuang et~al.(2024)Zhuang, Sun, Yu, Qiang, Wang, Zhang, and
  Dai}]{zhuang2024hydra}
Zhuang, Y.; Sun, H.; Yu, Y.; Qiang, R.; Wang, Q.; Zhang, C.; and Dai, B. 2024.
\newblock Hydra: Model factorization framework for black-box llm
  personalization.
\newblock \emph{Advances in Neural Information Processing Systems}, 37:
  100783--100815.

\end{thebibliography}

\clearpage
\appendix
\setcounter{secnumdepth}{2}
\renewcommand{\thesection}{\Alph{section}}
\setcounter{figure}{0}\setcounter{table}{0}\setcounter{equation}{0}
\renewcommand{\thefigure}{A\arabic{figure}}
\renewcommand{\thetable}{A\arabic{table}}
\renewcommand{\theequation}{A\arabic{equation}}
\begin{center}{\Large\bf Technical Appendix}\end{center}
\paragraph{Guide to the appendices.}\hfill\par\nobreak
{\setlength{\parindent}{0pt}\setlength{\parskip}{1pt}
\ref{app:profile}~~Per-User Profile Sizes\dotfill\pageref{app:profile}\par
\ref{app:beta}~~$\beta$ Sweep\dotfill\pageref{app:beta}\par
\ref{app:ci}~~Statistical Significance\dotfill\pageref{app:ci}\par
\ref{app:seeds}~~Multi-Seed Robustness\dotfill\pageref{app:seeds}\par
\ref{app:worst}~~Performance on the Hardest Users\dotfill\pageref{app:worst}\par
\ref{app:lmc}~~Linear-Mode Connectivity\dotfill\pageref{app:lmc}\par
\ref{app:sigma}~~Concentration Dynamics across $\alpha$\dotfill\pageref{app:sigma}\par
\ref{app:traces}~~DPO Training Dynamics\dotfill\pageref{app:traces}\par
\ref{app:rejsrc}~~Robustness to the Rejected-Response Source\dotfill\pageref{app:rejsrc}\par
\ref{app:authgap}~~The Authenticity Gap Across All Tasks\dotfill\pageref{app:authgap}\par
\ref{app:diversity}~~Output Diversity\dotfill\pageref{app:diversity}\par
\ref{app:llm_judge}~~A Cross-Family LLM-Judge Probe\dotfill\pageref{app:llm_judge}\par
\ref{app:embedding}~~The Long-Form Ranking Under a Semantic Metric\dotfill\pageref{app:embedding}\par
\ref{app:llama3}~~Second Base Model: Llama-3.1-8B-Instruct\dotfill\pageref{app:llama3}\par
\ref{app:gemma2}~~Cross-Family Base: Gemma-2-9B-it\dotfill\pageref{app:gemma2}\par
\ref{app:implicit}~~Implicit-Feedback Regime\dotfill\pageref{app:implicit}\par
\ref{app:gradient}~~Full Derivation of the $\sigma(-m)$ Gradient Gate\dotfill\pageref{app:gradient}\par
\ref{app:alpha_heldout}~~Held-Out Selection of $\alpha$\dotfill\pageref{app:alpha_heldout}\par
\ref{app:objectives}~~Additional Preference Objectives\dotfill\pageref{app:objectives}\par
\ref{app:matched}~~Matched Controls on LongLaMP\dotfill\pageref{app:matched}\par
}
\smallskip\noindent
Three carry the central claim: Appendix~\ref{app:gradient} (why the reference
is the bottleneck), \ref{app:llama3} (not a single-base artefact), and
\ref{app:implicit} (the deployment regime).

\paragraph{Compute and software.} Each experiment runs on a single NVIDIA
GPU (Linux, Python~3.11). The primary Llama-2 experiments run on an
A100 (80\,GB) and load the base model in 8-bit under PyTorch~2.5.1
(CUDA~12.4). The second-base checks (Appendices~\ref{app:llama3}
and~\ref{app:gemma2}) run on an RTX PRO 6000 (Blackwell, 96\,GB) and load the
base in half precision, identical across
all methods on that base, under PyTorch~2.8.0 (CUDA~12.8). All runs use
the same pinned libraries: Transformers~4.46.3, PEFT~0.18.1, TRL~0.12.2,
bitsandbytes~0.49.2, \texttt{rouge\_score}~0.1.2, and NLTK~3.9.1.

\section{Per-User Profile Sizes}
\label{app:profile}

\begin{figure}[t]
\centering
\includegraphics[width=\linewidth]{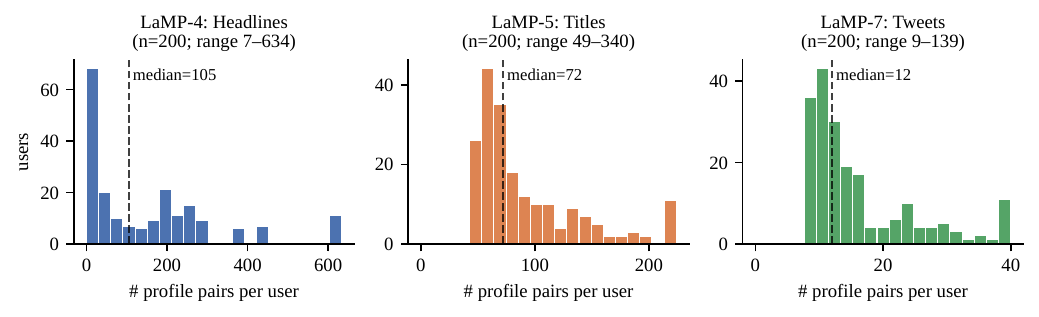}
\caption{Per-user profile-size distribution for our $N{=}200$ cohort
(seed 42) on LaMP-4/5/7. Under the LaMP user-based split, one of each user's
input--output pairs is held out as the test query and gold target, and the
rest form their profile. Median profile size ranges from 12 to 105 pairs
across the three tasks. Each reported task score is a mean over 200 such
per-user evaluations.}
\label{fig:profile_dist}
\end{figure}

Figure~\ref{fig:profile_dist} shows the per-user profile-size distribution
for our $N{=}200$ cohort. Profiles are small and heavy-tailed, which is what
makes the per-user signal tight and the reference choice matters.

\section{$\beta$ Sweep}
\label{app:beta}

Re-tuning plain DPO's $\beta$ does not close the gap to \method{}. Here
$\beta$ is the temperature that scales the implicit reward in the DPO loss
(Eq.~\ref{eq:dpo}).
Table~\ref{tab:beta} sweeps $\beta\!\in\!\{0.01,0.05,0.1,0.5\}$ at
$N_{\text{eval}}{=}200$ on the two worst-gap tasks. Even at its best $\beta$,
plain DPO falls short of \method{} on both.

\begin{table}[h]
\centering
\small
\setlength{\tabcolsep}{4pt}
\begin{tabular}{lccccc}
\toprule
& \multicolumn{2}{c}{LaMP-5} & & \multicolumn{2}{c}{LongLaMP-topic} \\
\cmidrule(lr){2-3}\cmidrule(lr){5-6}
$\beta$ & R-L & MET & & R-L & MET \\
\midrule
0.01    & .163 & .189 & & .134 & .171 \\
0.05    & .183 & .213 & & .134 & .172 \\
0.10    & .189 & .226 & & .132 & .173 \\
0.50    & .203 & .245 & & .133 & .171 \\
\midrule
DPO-WS  & .210 & .267 & & .119 & .104 \\
\method{} $\alpha{=}0.25$ & \textbf{.278} & .263 & & \textbf{.139} & \textbf{.184} \\
SFT     & .223 & \textbf{.299} & & .131 & .165 \\
\bottomrule
\end{tabular}
\caption{Plain DPO $\beta$ sweep at $N_{\text{eval}}{=}200$ (top block)
against reference methods at default $\beta{=}0.1$ (bottom block), on the two
worst-gap tasks. R-L $=$ ROUGE-L, MET $=$ METEOR. No $\beta$ lifts plain DPO
to \method{}'s level on either.}
\label{tab:beta}
\end{table}

\section{Statistical Significance}
\label{app:ci}

The full per-task confidence intervals (CI) table for \method{} $\alpha{=}0.25$ against each standard
endpoint and the SFT floor (user-level paired bootstrap, B$=$10{,}000,
$N_{\text{eval}}{=}200$) appears in the main text. We summarize it here. Against plain DPO, \method{}
has a CI strictly above zero on 9 of 12 task$\times$metric cells and is never
significantly worse (inconclusive on LaMP-4 METEOR, LongLaMP-abstract METEOR,
and LongLaMP-review ROUGE-L). Against DPO-WS, all six long-form cells are
significant in \method{}'s favor, plus LaMP-5 ROUGE-L. The sole
significant loss is on LaMP-4 METEOR.
Against the SFT floor, \method{} is significantly above on 7 of 12 cells, at
parity on both Review cells, and below only on LaMP-4 and on LaMP-5 METEOR.
Under the same protocol HyPO is significantly \emph{below} the SFT floor on 9
of 12 cells. It is significantly above on one (LongLaMP-topic METEOR) and
inconclusive on the remaining two.

\section{Multi-Seed Robustness}
\label{app:seeds}

\begin{figure}[h]
\centering
\includegraphics[width=\linewidth]{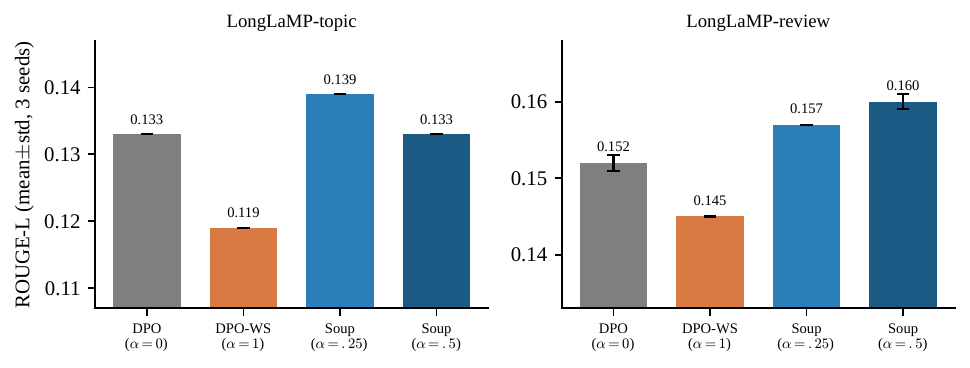}
\caption{Multi-seed ROUGE-L (mean$\pm$std over seeds 42/7/123,
$N_{\text{eval}}{=}200$) on the two main long-form tasks. The
\method{}~$>$~plain DPO~$>$~DPO-WS ranking holds on every seed. The
across-seed std ($\leq0.002$) is far smaller than the Soup-over-WS gap.}
\label{fig:seeds}
\end{figure}

\begin{figure}[h]
\centering
\includegraphics[width=\linewidth]{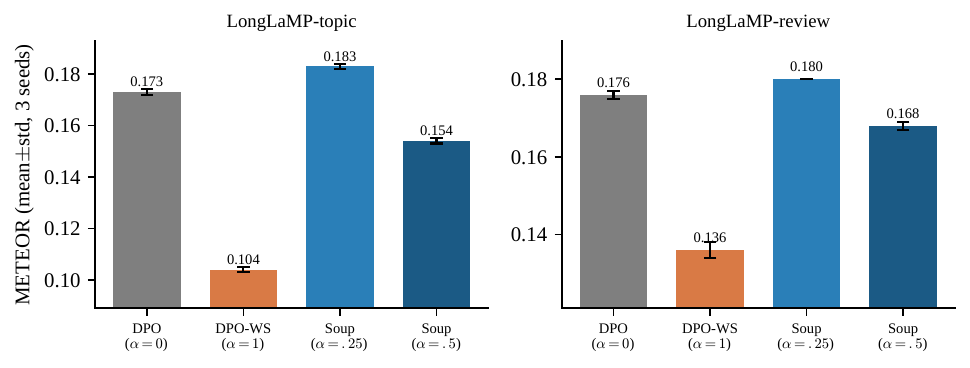}
\caption{Multi-seed METEOR (mean±std over seeds 42/7/123, $N_{\text{eval}}{=}200$) on the two main long-form tasks. The \method{} ($\alpha{=}0.25$) $>$ plain DPO $>$ DPO-WS ranking holds on every seed. The $\alpha{=}0.5$ bar falls below plain DPO on both tasks on this metric, which is why the fixed setting is $0.25$.}
\label{fig:seeds_meteor}
\end{figure}

Across three training seeds (42/7/123) on the two main long-form tasks
at $N_{\text{eval}}{=}200$, the \method{}~$>$~DPO~$>$~DPO-WS ordering
holds on every seed for \emph{both} metrics, with across-seed std $\leq.002$,
far smaller than the gap to DPO-WS (Figures~\ref{fig:seeds}
and~\ref{fig:seeds_meteor}). DPO-WS is the worst regime on both tasks
regardless of seed, and collapses hardest on METEOR (Topic $.104$ vs.\
\method{} $.183$).

\section{Performance on the Hardest Users}
\label{app:worst}

\begin{figure}[h]
\centering
\includegraphics[width=\linewidth]{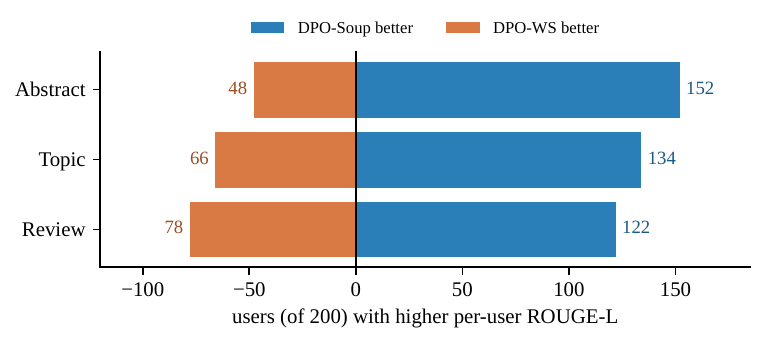}
\caption{Per-user head-to-head, \method{} ($\alpha{=}0.25$) vs.\ DPO-WS
on the three LongLaMP tasks ($N_{\text{eval}}{=}200$): number of users
with higher per-user ROUGE-L under each method. \method{} wins a
majority on every long-form task.}
\label{fig:winrate}
\end{figure}

The means in Table~\ref{tab:main} average over heterogeneous users.
Table~\ref{tab:worst} reports the worst-decile (10th-percentile) per-user
ROUGE-L on LongLaMP. DPO-WS is worst at the tail on every long-form task;
\method{} matches or beats every method. Head-to-head
(Fig.~\ref{fig:winrate}), \method{} beats DPO-WS on a majority of users on
every long-form task (152/200, 134/200, 122/200 on
abstract/topic/review), so the gain is not a few large wins masking losses.

\begin{table}[h]
\centering
\small
\setlength{\tabcolsep}{4pt}
\begin{tabular}{lccc}
\toprule
& Abstract & Topic & Review \\
Method (ROUGE-L p10) & & & \\
\midrule
DPO                      & .165 & .097 & .125 \\
DPO-WS                   & .128 & .055 & .105 \\
SFT                      & .155 & .091 & .129 \\
\method{} $\alpha{=}0.25$ & \textbf{.167} & \textbf{.103} & \textbf{.131} \\
\bottomrule
\end{tabular}
\caption{Worst-decile (10th-percentile) per-user ROUGE-L on LongLaMP,
$N_{\text{eval}}{=}200$: the score below which the hardest $10\%$ of users
fall. DPO-WS is lowest in every column. \method{} (bold) is highest.}
\label{tab:worst}
\end{table}

\section{Linear-Mode Connectivity}
\label{app:lmc}

\paragraph{Why this check is needed.} \method{} builds its reference by
averaging two models' weights, $\thetasoup=(1{-}\alpha)\thetab+\alpha\thetas$.
Averaging weights is not guaranteed to give a usable model. In general, the
straight line between two networks can pass through a region of high loss (a
\emph{barrier}). A model at an intermediate $\alpha$ could then be much worse than
either endpoint and would make a poor reference. Two models are
\emph{linearly mode-connected} (LMC) when no such barrier exists, i.e.\ the
whole segment between them stays low-loss and the interior points are coherent
models. We therefore verify that $\thetab$ ($\alpha{=}0$) and $\thetas$
($\alpha{=}1$) are linearly mode-connected before using any interior $\alpha$ as
a reference.

\begin{figure}[h]
\centering
\includegraphics[width=\linewidth]{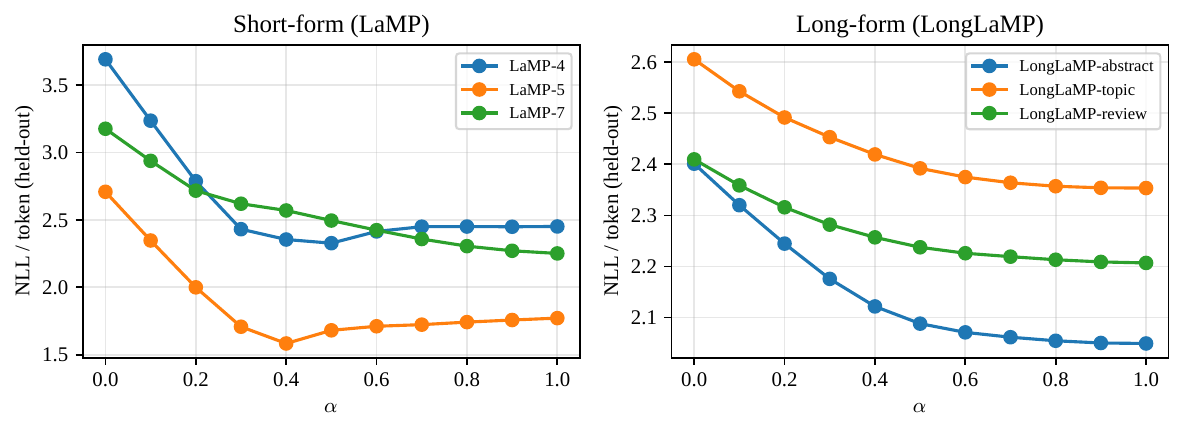}
\caption{Held-out NLL per token of authentic user responses under
$\theta_{\mathrm{soup}}(\alpha)=(1{-}\alpha)\thetab+\alpha\thetas$,
$\alpha\in\{0,0.1,\dots,1\}$, $N_{\text{eval}}{=}200$ users/task. No task
shows a loss barrier between the endpoints. Short-form tasks have an interior
minimum, and long-form tasks descend monotonically toward $\alpha{=}1$.}
\label{fig:lmc}
\end{figure}

\paragraph{Result: no barrier on any task.} Fig.~\ref{fig:lmc} plots the
per-token negative log-likelihood (NLL) that $\theta_{\mathrm{soup}}(\alpha)$
assigns to the users' held-out responses, with no per-user adapter attached,
for $\alpha\in\{0,0.1,\dots,1\}$. Conditioning on each test prompt, we sum
$-\!\log p$ over the tokens of every user's gold response and divide by the
total number of those tokens. Lower means the model finds the user's own text
more likely. On every task the curve is smooth with \emph{no
barrier} between the endpoints, so every interpolated reference is a coherent
model, not a broken average. This is expected here because $\thetas$ is the
base $\thetab$ plus a single SFT fine-tune, so the two endpoints stay in the
same low-loss region. This is the property that justifies the plain linear
interpolation used in the Method section.

\paragraph{Reading the curves.} Short-form tasks have an interior NLL minimum,
while long-form tasks descend monotonically toward $\alpha{=}1$. Note that
lowest NLL is \emph{not} the same as best task output. Long-form NLL favours
$\alpha{=}1$, yet long-form ROUGE-L prefers $\alpha{=}0.25$
(Table~\ref{tab:main}). As $\alpha\!\to\!1$ the per-user step stays close to
the pooled model and the hard-to-personalize tail collapses
(Appendix~\ref{app:worst}). LMC guarantees the interior is \emph{usable}. Which
interior $\alpha$ is \emph{best} is the separate question the rest of the paper
answers.

\section{Concentration Dynamics across $\alpha$}
\label{app:sigma}

\begin{figure}[h]
\centering
\includegraphics[width=\linewidth]{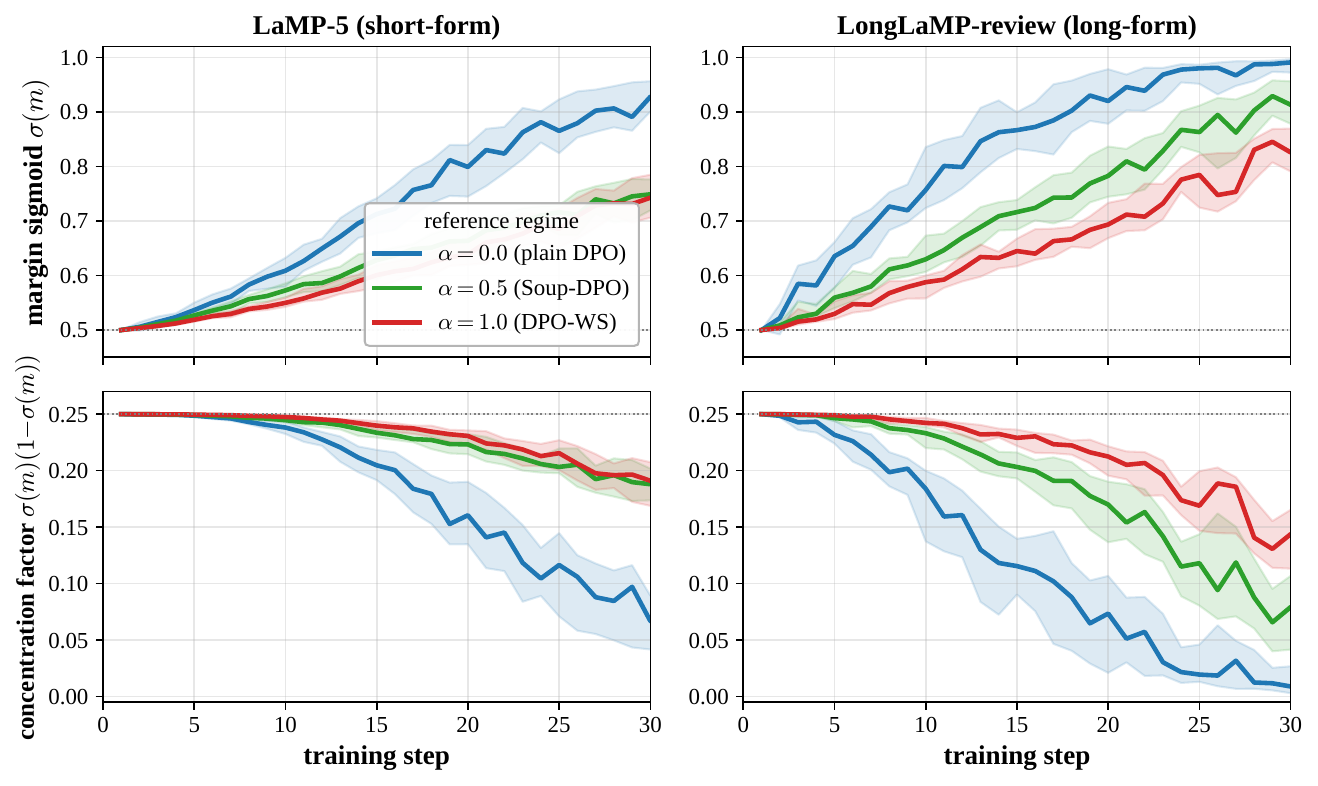}
\caption{Per-step DPO logit dynamics for three reference regimes
($\alpha{=}0$: plain DPO; $0.5$: \method{}; $1$: DPO-WS) on a short-form
(LaMP-5) and a long-form (LongLaMP-review) task. Top: median $\sigma(m)$.
Bottom: median concentration factor $\sigma(m)(1{-}\sigma(m))$. Bands are
across-user IQR. Lower $\alpha$ saturates faster.}
\label{fig:sigma}
\end{figure}

Fig.~\ref{fig:sigma} tracks $\sigma(m)$ and the concentration factor
$\sigma(m)(1{-}\sigma(m))$ over training for $\alpha\in\{0,0.5,1\}$ on a
short- and a long-form task. Plain DPO ($\alpha{=}0$) saturates fastest.
We hypothesize that the inverted base reward gap (Fig.~\ref{fig:neg_saturation})
lets it open a large margin by pushing the generic response down, so the integrated
concentration factor is lowest. DPO-WS ($\alpha{=}1$) keeps $\sigma(m)$ low
longest but its outputs become similar across users (Appendix~\ref{app:diversity}). \method{} sits between,
keeping the factor alive \emph{and} aimed at the user. Integrated median
concentration is \textbf{6.27/10.73/10.85} on LaMP-5 and
\textbf{3.74/6.43/8.35} on LongLaMP-review for $\alpha{=}0,0.5,1$. More
concentration is not better when the outputs become similar across users (Fig.~\ref{fig:failure_modes}, Appendix~\ref{app:diversity}).

\section{DPO Training Dynamics}
\label{app:traces}

\paragraph{User-direction share (Fig.~\ref{fig:failure_modes}, panel b).} We measure
how much of each update points at the user rather than at the generic
response by a direct gradient projection in LoRA parameter space. Per step
we take three gradients: the DPO update $\delta=\nabla_\theta\mathcal{L}_{\text{DPO}}$,
the user direction $u=\nabla_\theta\log\pi_\theta(y_w)$, and the generic
direction $v=\nabla_\theta\log\pi_\theta(y_l)$. Writing $\hat u,\hat v$ for
their unit vectors, the share is
\begin{equation}
\label{eq:dirshare}
\text{share}=\frac{|\langle \delta,\hat u\rangle|}
                  {|\langle \delta,\hat u\rangle|+|\langle \delta,\hat v\rangle|}\,,
\end{equation}
the fraction of the update's pull along the user axis versus the generic
axis. We take the median over steps and users at each $\alpha$, and bootstrap
($B{=}10{,}000$) both the median and the interior$-$DPO-WS difference for the
CIs in panel (b) of Fig.~\ref{fig:failure_modes}.

Our hypothesis is that plain DPO's base reference lets the margin grow by pushing the generic response down
rather than moving \emph{toward this user}, so less of its update points along the
user axis. \method{}'s reference has already absorbed the
generic-to-task gap, so the cheapest remaining margin gain is to become the
user. The margin it reaches is smaller than plain DPO's, but its update points
where the test sample rewards.

\paragraph{What training does to the chosen and rejected likelihoods.} For
every task we score the chosen and rejected responses before and after
training. We use the first four preference pairs of each $N_{\text{eval}}{=}200$ user under seed-42 cohort. Scores are per completion token, since $y_w$
and $y_l$ differ in length. These are the training pairs, so the tables show
how the optimizer spent its updates.

\begin{figure}[h]
\centering
\includegraphics[width=\linewidth]{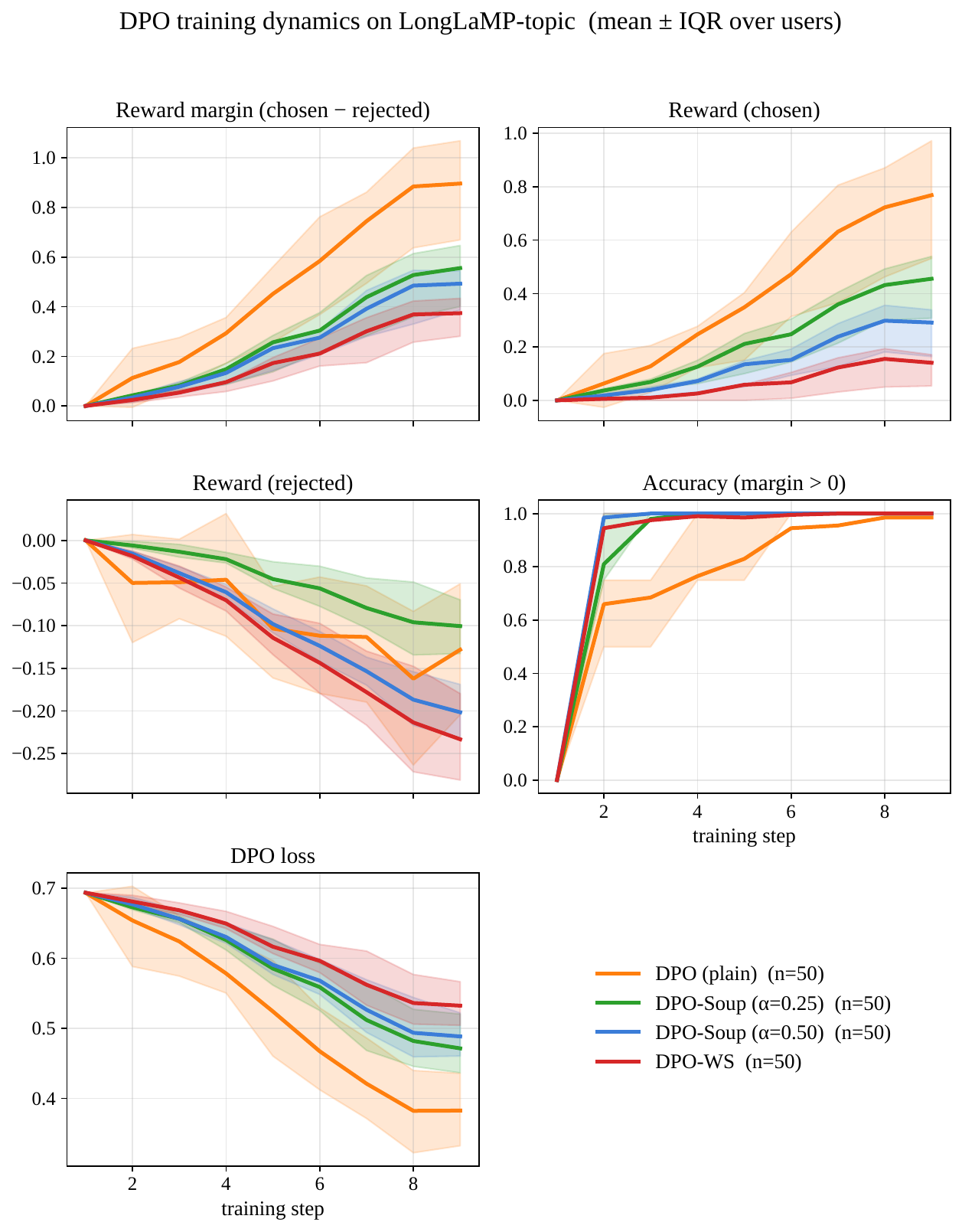}
\caption{Full five-panel DPO training dynamics on LongLaMP-topic (50 users;
mean $\pm$~IQR): reward margin, chosen/rejected rewards, preference accuracy,
and DPO loss. Plain DPO ($\alpha{=}0$) opens the largest margin and lowest loss
yet generates worse test outputs. Its per-user signal went into separating
chosen from rejected rather than matching the held-out target.}
\label{fig:traces_full}
\end{figure}

Table~\ref{tab:ba_end} reports where the two methods end. The user's own
response is more likely under \method{} on every task, by $0.16$ to $1.93$ per
token, with every paired bootstrap CI ($B{=}4{,}000$) excluding zero. Most of
that lead predates training: the soup model starts ahead, and per-user DPO
closes at most $18\%$ of that initial lead (on LaMP-5 the gap widens
instead; Table~\ref{tab:ba_delta}). Plain DPO
nonetheless ends with the larger margin $m$ on five of six tasks. It wins the
quantity the loss maximizes and loses the one the test sample rewards
(Fig.~\ref{fig:traces_full}). Table~\ref{tab:ba_delta} reports what training itself changed. On four of six
tasks the generic response falls faster per token than the user's own
rises. LaMP-5 is clearest: under plain DPO the user's text ends
marginally \emph{less} likely than it began while the generic loses
most of its probability. Under \method{} the user's text
gains and the generic loses about half as much. Elsewhere \method{} moves
less because it already starts higher.

\begin{table}[h]
\centering
\small
\setlength{\tabcolsep}{3pt}
\begin{tabular}{l cc cc}
\toprule
& \multicolumn{2}{c}{$\Delta\log\pi(y_w)$: \method{} $-$ DPO} & \multicolumn{2}{c}{margin $m$ reached} \\
\cmidrule(lr){2-3}\cmidrule(lr){4-5}
Task & per token & 95\% CI & DPO & Soup \\
\midrule
LaMP-4    & $+1.46$ & $[1.40, 1.53]$ & $3.75$ & $3.79$ \\
LaMP-5    & $+1.93$ & $[1.85, 2.02]$ & $4.15$ & $3.06$ \\
LaMP-7    & $+1.05$ & $[1.01, 1.10]$ & $1.08$ & $0.74$ \\
Abstract  & $+0.26$ & $[0.25, 0.27]$ & $7.38$ & $6.07$ \\
Topic     & $+0.20$ & $[0.19, 0.21]$ & $1.52$ & $0.99$ \\
Review    & $+0.16$ & $[0.15, 0.16]$ & $2.18$ & $1.64$ \\
\bottomrule
\end{tabular}
\caption{End of training on the same cohort. Left: per-token
$\log\pi(y_w)$ under \method{} minus plain DPO, with a paired bootstrap CI
over users. Right: the reward margin $m$ each method reaches.}
\label{tab:ba_end}
\end{table}

\begin{table}[h]
\centering
\small
\setlength{\tabcolsep}{4pt}
\begin{tabular}{l cc cc}
\toprule
& \multicolumn{2}{c}{plain DPO} & \multicolumn{2}{c}{\method{} $\alpha{=}0.25$} \\
\cmidrule(lr){2-3}\cmidrule(lr){4-5}
Task & $y_w$ & $y_l$ & $y_w$ & $y_l$ \\
\midrule
LaMP-4    & $+0.28$ & $-1.66$ & $+0.15$ & $-1.81$ \\
LaMP-5    & $-0.02$ & $-1.82$ & $+0.50$ & $-1.01$ \\
LaMP-7    & $+0.23$ & $-0.16$ & $+0.01$ & $-0.27$ \\
Abstract  & $+0.12$ & $-0.56$ & $+0.10$ & $-0.46$ \\
Topic     & $+0.04$ & $-0.03$ & $+0.03$ & $-0.03$ \\
Review    & $+0.05$ & $-0.07$ & $+0.03$ & $-0.08$ \\
\bottomrule
\end{tabular}
\caption{Per-token change $\Delta\log\pi$ of the user's response $y_w$ and the
generic response $y_l$, from initialization to end of
training ($N_{\text{eval}}{=}200$, four pairs per user). Negative means the
model made that response less likely.}
\label{tab:ba_delta}
\end{table}

\section{Robustness to the Rejected-Response Source}
\label{app:rejsrc}

\begin{table}[h]
\centering
\small
\setlength{\tabcolsep}{3pt}
\begin{tabular}{llcccc}
\toprule
& & \multicolumn{2}{c}{LaMP-5} & \multicolumn{2}{c}{Review} \\
\cmidrule(lr){3-4}\cmidrule(lr){5-6}
Rej. & Method ($\alpha$) & R-L & MET & R-L & MET \\
\midrule
\multirow{3}{*}{GPT}
 & DPO (0) & .189 & .226 & .155 & .176 \\
 & \method{} (0.25) & \textbf{.278} & \textbf{.263} & \textbf{.157} & \textbf{.180} \\
 & DPO-WS (1) & .163$^\dagger$ & .214$^\dagger$ & .146$^\dagger$ & .127$^\dagger$ \\
\midrule
\multirow{3}{*}{Llama}
 & DPO (0) & .204 & .245 & .153 & .176 \\
 & \method{} (0.25) & \textbf{.309} & .290 & \textbf{.158} & \textbf{.177} \\
 & DPO-WS (1) & .221 & \textbf{.291} & .141 & .114 \\
\bottomrule
\end{tabular}
\caption{Rejected-response robustness ablation at $N{=}200$. The method
ranking is preserved across both rejected sources. Absolute scores shift only
mildly. $\dagger$: $N{=}50$ in the original paper run.}
\label{tab:rejsrc}
\end{table}

Each DPO pair contrasts the user's authentic response (chosen) against a
style-agnostic generation (rejected). The default rejected response is
produced once per profile pair by gpt-3.5-turbo (temperature $0$, at most 300
tokens). The task input is prepended with a fixed instruction:
\emph{``Respond to the following in a completely neutral, generic style with
no distinctive formatting, punctuation patterns, or personal voice. Be direct
and factual.''} To check that the result does not depend
on \emph{which} model produces those rejected responses, we regenerate them
with Llama-2-7B-chat in place of gpt-3.5-turbo, using the same neutral-style
instruction and greedy decoding. We then retrain all three reference regimes
at $N{=}200$. Table~\ref{tab:rejsrc} gives the full comparison.

Evaluation decoding everywhere in the paper is greedy, with per-task
generation caps of 50 new tokens on the three LaMP tasks and 350/400/350 on
LongLaMP abstract/topic/review. \method{} ($\alpha{=}0.25$) remains the best DPO-family method and beats plain
DPO on every cell under both sources. Absolute scores shift only mildly. So the
effect comes from the reference, not from the model that generated the
rejected responses.

\section{The Authenticity Gap Across All Tasks}
\label{app:authgap}

The main text shows the base reward gap $g_0=\beta[\log\pi_{\mathrm{base}}(y_w
\mid x)-\log\pi_{\mathrm{base}}(y_{\mathrm{neg}}\mid x)]$ is inverted on
LongLaMP-review (Fig.~\ref{fig:neg_saturation}). Here we verify this across
all six tasks. We also rule out a simpler explanation: that the authentic
response is just longer than the generic one.

For each task we take the $(x, y_w, y_{\mathrm{neg}})$ triples used in training
(user's authentic response vs.\ a gpt-3.5-turbo style-agnostic generation) and
compute $g_0$ under the base Llama-2-7B-chat model for every profile pair
($3.7$k--$32$k pairs per task, $200$ users). We report $g_0$ two ways (Table~\ref{tab:authgap}). The raw
version uses each completion's total log-probability. The per-token version
divides by token count first, so a length difference cannot drive the gap.

\begin{table}[h]
\centering
\small
\setlength{\tabcolsep}{5pt}
\begin{tabular}{lcccc}
\toprule
& \multicolumn{2}{c}{raw $g_0$} & \multicolumn{2}{c}{per-token $g_0$} \\
\cmidrule(lr){2-3}\cmidrule(lr){4-5}
Task & \% $<0$ & median & \% $<0$ & median \\
\midrule
LaMP-4            & 96\% & $-4.2$  & 91\%  & $-0.19$ \\
LaMP-5            & 87\% & $-2.0$  & 98\%  & $-0.22$ \\
LaMP-7            & 11\% & $+1.9$  & 7\%   & $+0.10$ \\
LongLaMP-abstract & 99\% & $-40.1$ & 100\% & $-0.12$ \\
LongLaMP-topic    & 100\%& $-59.9$ & 98\%  & $-0.12$ \\
LongLaMP-review   & 100\%& $-82.8$ & 91\%  & $-0.10$ \\
\bottomrule
\end{tabular}
\caption{Base reward gap $g_0$ across all six tasks. \% $<0$ is the fraction of
user profile pairs where the base model prefers the generic response. The gap
holds on five of six tasks under both raw and per-token $g_0$, so it is not an
artifact of response length. LaMP-7 (tweet paraphrase) is the exception.}
\label{tab:authgap}
\end{table}

\begin{figure}[h]
\centering
\includegraphics[width=\linewidth]{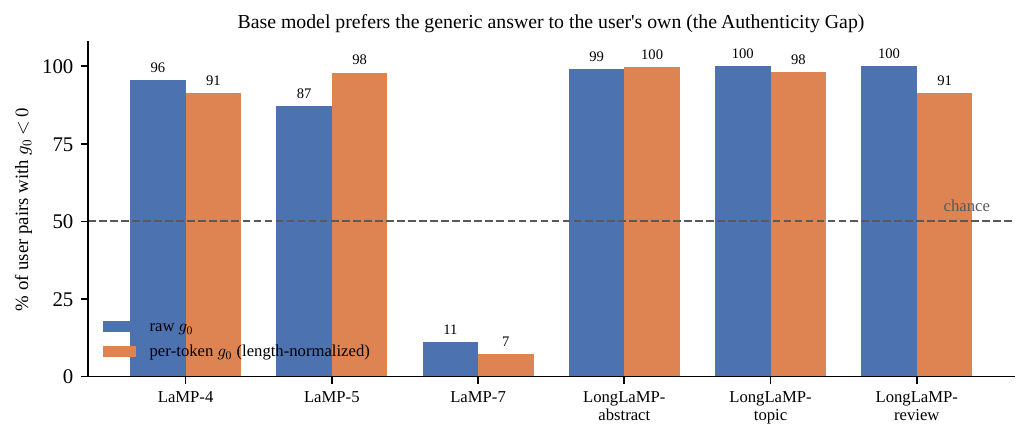}
\caption{Fraction of user pairs with $g_0<0$ per task, raw vs.\ per-token. Both
bars sit near $100\%$ on five of six tasks. LaMP-7 alone falls below chance.}
\label{fig:authgap}
\end{figure}

On five of the six tasks the base model prefers the generic response for the
large majority of user pairs ($87$--$100\%$ raw, $91$--$100\%$ per-token; Fig.~\ref{fig:authgap}), so the
Authenticity Gap is a general property of the setting rather than an anomaly of
one task or of response length.

\section{Output Diversity: DPO-WS Produces Repetitive Text}
\label{app:diversity}

ROUGE-L and METEOR compare each output to the gold reference. Therefore, DPO-WS's low
scores could mean its text is merely \emph{different}. We check this
without the gold reference, by looking at the text itself. For the same
$N_{\text{eval}}{=}200$ long-form outputs we measure two things:
\textbf{distinct-2}, the fraction of word-pairs that are unique (lower means the
model repeats itself), and \textbf{self-BLEU}, how similar one user's output is
to other users' outputs (higher means everyone gets near-identical text). The
four methods produce similar-length outputs (227--266 words), so any gap is not
a length effect. Table~\ref{tab:diversity} reports both metrics across the three
long-form tasks.

\begin{table}[h]
\centering
\small
\setlength{\tabcolsep}{2pt}
\begin{tabular}{@{}lcccccc@{}}
\toprule
& \multicolumn{2}{c}{Abstract} & \multicolumn{2}{c}{Topic}
& \multicolumn{2}{c}{Review} \\
\cmidrule(lr){2-3}\cmidrule(lr){4-5}\cmidrule(lr){6-7}
Method & D2 & sBLEU & D2 & sBLEU & D2 & sBLEU \\
\midrule
SFT                       & .281 & \textbf{.100} & .569 & .063 & .527 & .073 \\
DPO ($\alpha{=}0$)        & .465 & .093 & .597 & .057 & .565 & .080 \\
DPO-WS ($\alpha{=}1$)     & \textbf{.199} & .094 & \textbf{.174} & \textbf{.084} & \textbf{.255} & \textbf{.094} \\
\method{} $\alpha{=}0.25$ & .433 & .097 & .570 & .058 & .547 & .078 \\
\bottomrule
\end{tabular}
\caption{Reference-free output diversity on LongLaMP,
$N_{\text{eval}}{=}200$. D2 $=$ distinct-2 (higher is more varied).
sBLEU $=$ self-BLEU (lower is less templated across users). Bold marks the
most repetitive cell per metric--task. This is DPO-WS in all but abstract
self-BLEU, where the four methods fall within $.007$.}
\label{tab:diversity}
\end{table}

DPO-WS is the most repetitive method on every task ($\sim$2--3$\times$ fewer
unique word-pairs), while \method{}, DPO, and SFT stay in a healthy band. This
is independent evidence for the over-constraining we describe in the Analysis
section: DPO-WS does not just match the user's text less well, it generates
repetitive, templated outputs that look the same across users (distinct-2
$.174$ on Topic vs.\ $.570$ for \method{}). The metric separates only DPO-WS.
\method{} and SFT are equally diverse, so diversity does not explain
\method{}'s edge over SFT (Table~\ref{tab:main}).

\section{A Cross-Family LLM-Judge Probe of Style Fidelity}
\label{app:llm_judge}

ROUGE-L and METEOR measure overlap with a single reference. They do not
directly measure whether an output matches \emph{this} user's style. We
measured this with a pairwise LLM judge comparing \method{}
($\alpha{=}0.25$) against per-user SFT on the two long-form tasks, and
repeated it with three independent judge models to check whether the result
depends on which judge is used. Each test case gives the judge two
\emph{candidates}: the \method{} output and the per-user SFT output. It also
gives a \emph{style reference}, up to four samples of that user's own past
writing drawn from their profile. The gold test target is never shown, to
avoid re-measuring reference overlap. The judge is asked which candidate
better reproduces the user's writing style.
We control position bias by scoring each pair in both A/B orders and
counting a win only when the verdict is order-consistent. We also require the
judge to name two specific stylistic features and attribute each to a
candidate. This suppresses generic ``conversational tone'' responses.

\begin{table}[h]
\centering
\small
\setlength{\tabcolsep}{4pt}
\begin{tabular}{llccc}
\toprule
Judge (family) & Task & Soup & SFT & Tie/flip \\
\midrule
gpt-4o-mini (OpenAI)        & Review & .36 & .18 & .46 \\
gpt-4o-mini (OpenAI)        & Topic  & .44 & .18 & .39 \\
Llama-3.3-70B (Meta)$^\dagger$    & Review & .20 & .20 & .60 \\
Claude-Opus (Anthropic)$^\dagger$ & Review & .25 & .25 & .50 \\
\bottomrule
\end{tabular}
\caption{Pairwise style-fidelity judgments, \method{} $\alpha{=}0.25$ vs.\
per-user SFT, fraction of users (order-consistent). gpt-4o-mini rows are
$N_{\text{eval}}{=}200$. $^\dagger$ marks small-$N$ spot-checks with the other
two judges. The pro-\method{} lean under gpt-4o-mini does not reproduce
under either of them.}
\label{tab:llm_judge}
\end{table}

Under gpt-4o-mini (Table~\ref{tab:llm_judge}), \method{} is judged more style-faithful than SFT on
roughly two-thirds of the \emph{decided} pairs. However, this lean is
judge-dependent: two other judge models (Llama-3.3-70B,
Claude-Opus) rate \method{} and SFT as statistically indistinguishable on
style ($\approx$25\% each way, with half or more of pairs
order-inconsistent ties). The large tie fraction under every judge
reflects that the two methods produce near-identical outputs on many
users. We therefore treat the comparison as inconclusive and do not claim a
style-fidelity advantage for \method{} over SFT. The headline claims rest on
the mechanism and on ROUGE-L/METEOR with user-level bootstrap CIs
(Tables~1 and~2 of the main text), neither of which uses an LLM judge.
A single LLM judge is not reliable enough here, so we require agreement
across judges before making a style claim.

\section{The Long-Form Ranking Under a Semantic Metric}
\label{app:embedding}

ROUGE-L and METEOR count only n-gram overlap (Limitations). The long-form
ranking might therefore reflect that overlap on single samples rather than
content quality. We re-score the \emph{same}
$N_{\text{eval}}{=}200$ long-form predictions with a reference-based
\emph{semantic} metric: sentence-embedding cosine similarity between each
prediction and its gold reference. Unlike the LLM judge
(Appendix~\ref{app:llm_judge}), this metric is deterministic, offline, and
free of any dependence on the choice of judge. As a robustness check we report
two \textsc{Sentence-BERT} embedders~\cite{reimers2019sentencebert}: a strong
one (all-mpnet-base-v2, 768-d~\cite{song2020mpnet}) and a lightweight one
(all-MiniLM-L6-v2, 384-d~\cite{wang2020minilm}).

\begin{table}[h]
\centering
\small
\setlength{\tabcolsep}{4pt}
\begin{tabular}{lccc@{\hskip 10pt}ccc}
\toprule
& \multicolumn{3}{c}{mpnet} & \multicolumn{3}{c}{MiniLM} \\
\cmidrule(lr){2-4}\cmidrule(lr){5-7}
Method & Abs. & Top. & Rev. & Abs. & Top. & Rev. \\
\midrule
SFT                       & .827 & .464 & .632 & .777 & .452 & .578 \\
DPO ($\alpha{=}0$)        & .833 & .469 & .630 & .795 & .463 & .581 \\
DPO-WS ($\alpha{=}1$)     & .797 & .403 & .590 & .732 & .341 & .498 \\
\method{} $\alpha{=}0.25$ & \textbf{.838} & \textbf{.488} & \textbf{.642}
                          & \textbf{.795} & \textbf{.476} & \textbf{.590} \\
\bottomrule
\end{tabular}
\caption{Embedding-cosine similarity to the gold reference on LongLaMP,
$N_{\text{eval}}{=}200$ (Abs./Top./Rev. = abstract/topic/review).
\method{} is best or tied-best and DPO-WS worst on every task under \emph{both}
embedders, matching the ROUGE-L/METEOR ordering (Table~\ref{tab:main}).}
\label{tab:embedding}
\end{table}

The embedding metric gives the same ordering as the headline results,
\method{} $> \text{SFT} > \text{DPO-WS}$, on all three long-form tasks and
under both embedders (Table~\ref{tab:embedding}). \method{} beats SFT by $.009$--$.025$ cosine and
DPO-WS by $.042$--$.135$. The DPO-WS long-form collapse looks if
anything \emph{worse} here than under ROUGE-L. The absolute gaps are small,
so we do not read a large quality difference into them. The point is only
that the \emph{ranking} stays the same when we switch from a word-overlap
metric to a meaning-based one. Cosine to the gold
reference measures how close an output is to the \emph{target answer}, not
how well it matches the \emph{user's own style}. That question is the one the
LLM judge (Appendix~\ref{app:llm_judge}) leaves open. This result speaks only
to whether the ranking is robust.

\section{Second Base Model: Llama-3.1-8B-Instruct}
\label{app:llama3}

All experiments in the main text use Llama-2-7B-chat. This raises a
question: does \method{}'s advantage over plain DPO and DPO-WS hold beyond
that one model? To find out, we rerun the DPO-family comparison
on a second base model, Llama-3.1-8B-Instruct (the Llama-3 counterpart of
Llama-2-chat). We use the
two main long-form tasks, $N_{\text{eval}}{=}200$, and the same
hyperparameters as before. The pooled-SFT reference $\thetas$ is retrained
on the new base. The per-user preference pairs (chosen $=$ authentic,
rejected $=$ gpt-3.5-turbo style-agnostic) are unchanged.

\begin{table}[h]
\centering
\small
\setlength{\tabcolsep}{3.5pt}
\begin{tabular}{l cc cc}
\toprule
& \multicolumn{2}{c}{LongLaMP-topic} & \multicolumn{2}{c}{LongLaMP-review} \\
\cmidrule(lr){2-3}\cmidrule(lr){4-5}
Method & Llama-2 & Llama-3 & Llama-2 & Llama-3 \\
\midrule
DPO ($\alpha{=}0$)        & .132 & \textbf{.135} & .155 & .155 \\
DPO-WS ($\alpha{=}1$)     & .119 & .116 & .145 & .145 \\
\method{} $\alpha{=}0.25$ & \textbf{.139} & \textbf{.135} & .157 & \textbf{.163} \\
\method{} $\alpha{=}0.5$  & .133 & .122 & \textbf{.160} & .159 \\
\bottomrule
\end{tabular}
\caption{Second-base check (ROUGE-L, $N_{\text{eval}}{=}200$, higher
is better). Bold marks the best method per base--task. DPO-WS is the worst
in every column on both bases, so DPO-WS's failure is not special
to Llama-2. The interior optimum wins on review and holds on
topic.}
\label{tab:llama3}
\end{table}

The check is partial but useful (Table~\ref{tab:llama3}), and it splits
into two parts. The first
part holds up across both models, and it answers the question we started with.
The fully task-adapted reference (DPO-WS, $\alpha{=}1$) is the
worst regime on long-form generation under the second base as well, and at
a similar magnitude. On LongLaMP-topic it sits at $.116$ ROUGE-L while
every other method stays at $\geq.122$, mirroring the Llama-2 ordering
($.119$ vs.\ $\geq.132$). So the over-constraining effect from the
Analysis section carries over to the new base. The second part depends on the base. It concerns exactly where the best
interior point sits. \method{} at $\alpha{=}0.25$ beats both endpoints on
review (as it did on Llama-2), but only ties plain DPO on topic. This
matches the Limitations note: the best $\alpha^\star$ and the size of the
\method{}-over-DPO gap can shift with a stronger base, but the
$\alpha{=}1$ endpoint is still the wrong choice for long-form
personalization. The Llama-3 numbers are single-seed
$N_{\text{eval}}{=}200$ estimates, so we read the topic tie and the review
win as a direction, not as precise effect sizes.

\section{Cross-Family Base: Gemma-2-9B-it}
\label{app:gemma2}

Llama-2 and Llama-3.1 come from the same model family and share a
tokenizer and training recipe, so a Llama-only check still leaves one
question open: does this advantage hold beyond that family? To check, we
run the full five-method comparison on a base from a \emph{different}
family, Gemma-2-9B-it \citep{team2024gemma2}. We use all three long-form
LongLaMP tasks, $N_{\text{eval}}{=}200$, and the same per-user
hyperparameters. The DPO sequence length is capped at 768 rather than
1024 for memory. The cap applies to all five methods, so it cannot explain
the differences between them. The pooled-SFT reference $\thetas$ is retrained on
Gemma-2. The per-user preference pairs are unchanged, and every cell uses
the full 200-user set with no skipped users.

\begin{table}[h]
\centering
\small
\setlength{\tabcolsep}{4pt}
\begin{tabular}{l ccc}
\toprule
Method & Abstract & Topic & Review \\
\midrule
SFT (floor)               & \textbf{.245} & .118 & .142 \\
DPO ($\alpha{=}0$)        & .212 & \underline{.131} & .146 \\
DPO-WS ($\alpha{=}1$)     & .221 & .117 & .147 \\
\method{} $\alpha{=}0.25$ & \underline{.242} & \textbf{.137} & \underline{.153} \\
\method{} $\alpha{=}0.5$  & .236 & .122 & \textbf{.155} \\
\bottomrule
\end{tabular}
\caption{Cross-family check on Gemma-2-9B-it (ROUGE-L,
$N_{\text{eval}}{=}200$). Bold/underline = best/second-best per task. The
interior \method{} reference beats both endpoints on all three tasks. DPO-WS
collapses to worst on topic ($.117$). Single-seed point estimates, read as
direction.}
\label{tab:gemma2}
\end{table}

\paragraph{What transfers.} The interior reference
beats both endpoints on \emph{every} Gemma task
(Table~\ref{tab:gemma2}): at its better interior $\alpha$, \method{} tops
both plain DPO and DPO-WS on all three. This is the main claim of the
paper (that neither the base nor the fully task-adapted endpoint is the
right reference), and it holds on a non-Llama base too.

\paragraph{What depends on the base and task.} How
\emph{big} the DPO-WS collapse is does not carry over evenly. On topic,
where the per-output user signal is weakest, DPO-WS collapses cleanly to
the worst row ($.117$, below the $.118$ SFT floor), matching what we saw on
Llama. On abstract the collapse is smaller (DPO-WS $.221$ is below the SFT
floor but above plain DPO), and on review it does not happen at all (DPO-WS
$.147$ sits near the top, and the best reference is the slightly
higher-$\alpha$ $\thetasoup$ at $\alpha{=}0.5$). This is the same split
as on Llama-3 (Appendix~\ref{app:llama3}). Which endpoint fails hardest,
and the exact interior $\alpha^\star$, are base- and task-specific and must
be tuned per setting.

\section{Implicit-Feedback Regime: Testing the Deployment Claim}
\label{app:implicit}

Throughout the main text the chosen response is the user's
\emph{authentic} text, so we can train SFT on that target and per-user SFT
is a meaningful baseline. The deployment case we argue is most common,
however, is the opposite one: a preference signal exists (implicit feedback
such as clicks, edits, or thumbs) but no text written by the user does. SFT could
then only imitate a preferred candidate, not the user's own writing, so the
natural baseline is plain per-user DPO. The main results do not directly test that setting. We test
it here.

\paragraph{Constructing implicit-feedback pairs.} We build preference pairs
in which \emph{both} the chosen and the rejected response are
model-generated. For each profile input $x_i^k$,
we sample $K{=}4$ candidate responses from the \emph{base} model and score
each one by how much it sounds like the user. The scorer is
LUAR-MUD~\citep{rivera2021luar}, an authorship-embedding model trained to
tell authors apart from writing style alone. It can therefore rank
candidates by ``does this sound like this user?'' without a gold answer.
We build one style vector for user $i$ from the user's \emph{profile
outputs} (their real past writing, never the held-out test target) and rank
the $K$ candidates by cosine similarity to it. The \emph{chosen} response
is the highest-scoring candidate (``implicit thumbs-up'') and the
\emph{rejected} is the lowest (``implicit thumbs-down'').

The profile provides a
\emph{style reference}
for ranking, a stand-in for the real clicks or edits a deployed system
would see. It is never an imitation target, so this experiment does not
reintroduce SFT. The signal is deliberately weak: the gap between
chosen and rejected is real but modest (median LUAR margin $\approx 0.10$
cosine), as expected for a
preference-only signal. Evaluation is not circular: LUAR only builds the
pairs. All reported scores are ROUGE-L/METEOR against the gold reference,
which is never seen in training. We run the two main long-form tasks
(LongLaMP-topic and -review) on the full $N_{\text{eval}}{=}200$ set of
users, seed 42, with every other hyperparameter identical to the main DPO
runs.

\paragraph{Result: the soup reference helps under implicit feedback.}
Table~\ref{tab:implicit_full} compares plain per-user DPO ($\alpha{=}0$) against
\method{} ($\alpha{=}0.25$) on the implicit-feedback pairs, with user-level
paired-bootstrap (B$=$10{,}000) 95\% CIs. \method{} beats plain DPO on all
four task$\times$metric cells and the gain is CI-significant on three of
four (both metrics on topic, ROUGE-L on review). The fourth (review METEOR,
$+.0021$) is positive but not significant. The effect sizes match the
long-form gains from the gold-target experiments in Table~\ref{tab:main} (e.g.\ topic
$+.0063$/$+.0117$ here vs.\ $+.006$/$+.011$ there). The advantage of an
interior reference therefore still holds when the chosen response is picked
by implicit feedback rather than being the user's own authentic response
(the gold text). This directly supports the deployment argument in the
Limitations: in the implicit-feedback regime, \method{} is an improvement over
the plain per-user DPO that practitioners would otherwise use.

\begin{table}[h]
\centering
\small
\setlength{\tabcolsep}{2pt}
\begin{tabular}{llccc}
\toprule
Task & Metric & DPO & \method{} & $\Delta$~[95\% CI] \\
\midrule
\multirow{2}{*}{Topic}
 & R-L & .1327 & \textbf{.1390} & $+.0063^\star$~[$+.0041,+.0086$] \\
 & MET & .1691 & \textbf{.1808} & $+.0117^\star$~[$+.0074,+.0161$] \\
\midrule
\multirow{2}{*}{Review}
 & R-L & .1525 & \textbf{.1566} & $+.0041^\star$~[$+.0017,+.0066$] \\
 & MET & .1743 & \textbf{.1764} & $+.0021$\phantom{$^\star$}~[$-.0014,+.0056$] \\
\bottomrule
\end{tabular}
\caption{Implicit-feedback regime ($N_{\text{eval}}{=}200$, seed 42):
\method{} ($\alpha{=}0.25$) vs.\ plain DPO when both chosen and rejected are
base-model candidates ranked by a LUAR authorship embedding, with \emph{no
user-written target}. $\Delta$ is \method{}$-$DPO with
user-level paired bootstrap (B$=$10{,}000) 95\% CI. $^\star$ = CI excludes 0.}
\label{tab:implicit_full}
\end{table}

\section{Full Derivation of the $\sigma(-m)$ Gradient Gate}
\label{app:gradient}
The Analysis section states that the per-user DPO
gradient and Hessian are pre-multiplied by $\sigma(-m)$ and
$\sigma(m)(1{-}\sigma(m))$ respectively. We derive both here. The algebra
establishes two things: those gate and curvature factors, and that DPO is
\emph{not} stuck in a dead-gradient state at initialization. It does not
show that, starting from the base reference, pushing the generic response
down is the cheaper route. We treat this as a hypothesis: the measurements
in Table~\ref{tab:ba_delta} support it, but the algebra does not prove it.

\paragraph{Setup and notation.} For a prompt $x$ with chosen response
$y_w$ (the user's authentic output) and rejected response $y_l$ (the
style-agnostic generation), define the per-token-summed log-ratios
\begin{equation}
h_\phi \;=\; \log\frac{\pi_\phi(y_w\mid x)}{\pi_\phi(y_l\mid x)},
\qquad
h_{\text{ref}} \;=\; \log\frac{\pi_{\text{ref}}(y_w\mid x)}{\pi_{\text{ref}}(y_l\mid x)} .
\end{equation}
Here the \emph{policy} $\pi_\phi$ is the base model with the per-user
adapter $\phi$ attached. The reference $\pi_{\text{ref}}$ is the frozen
model it is scored against.
The DPO loss simplifies to a single argument under these
definitions. Starting from Eq.~\ref{eq:dpo} and grouping the four log terms by
model:
\begin{align}
\mathcal{L}_{\text{DPO}}
&= -\log\sigma\!\Big(
   \beta \log \tfrac{\pi_\phi(y_w\mid x)}{\pi_{\text{ref}}(y_w\mid x)}
 - \beta \log \tfrac{\pi_\phi(y_l\mid x)}{\pi_{\text{ref}}(y_l\mid x)}
   \Big) \notag\\
&= -\log\sigma\!\Big(
   \beta\big[\log\tfrac{\pi_\phi(y_w\mid x)}{\pi_\phi(y_l\mid x)}
           - \log\tfrac{\pi_{\text{ref}}(y_w\mid x)}{\pi_{\text{ref}}(y_l\mid x)}\big]
   \Big) \notag\\
\label{eq:loss_h}
&= -\log\sigma\!\big(\beta(h_\phi-h_{\text{ref}})\big),
\end{align}
where the middle step regroups the chosen/rejected log-probabilities of each
model into the policy and reference log-ratios $h_\phi$ and $h_{\text{ref}}$.
The argument of the sigmoid is the usual DPO reward margin (as in the
Analysis section of the main text):
\begin{align}
\label{eq:sdef}
m \;&=\; \beta\,(h_\phi - h_{\text{ref}}) \notag\\
  \;&=\; \beta\log\tfrac{\pi_\phi(y_w)}{\pi_\phi(y_l)}
       - \beta\log\tfrac{\pi_{\text{ref}}(y_w)}{\pi_{\text{ref}}(y_l)},
\end{align}
positive when the policy ranks the chosen response above the rejected one
relative to the reference. In terms of it the loss is
$\mathcal{L}_{\text{DPO}}=-\log\sigma(m)$.

\paragraph{The margin at step 0.} At initialization the adapter contributes
nothing, since standard LoRA initialization zeroes its output matrix. The
policy is therefore the untouched starting model,
$\pi_\phi=\pi_{\text{init}}$, and we write $\phi{=}0$ for this point. The margin then reduces to the gap between
where the policy starts and what it is kept close to:
\begin{align}
\label{eq:s0}
m_0\;\equiv\;m(\phi{=}0)\;&=\;\beta\big(h_{\text{init}}-h_{\text{ref}}\big), \notag\\
\text{where}\quad
h_{\text{init}}\;&=\;\log\tfrac{\pi_{\text{init}}(y_w)}{\pi_{\text{init}}(y_l)} .
\end{align}
Two cases follow:
\begin{equation}
\label{eq:s0cases}
m_0=
\begin{cases}
0, & \text{if } \pi_{\text{init}}=\pi_{\text{ref}},\\[2pt]
\neq 0, & \text{otherwise.}
\end{cases}
\end{equation}
In the first case the gate is half-open, $\sigma(-m_0)=\sigma(0)=0.5$, so
there is no preference yet and the update is unblocked. This is exactly why
\method{} ties the initialization and the reference to the same $\thetasoup$
(the Method section): it forces the first row of \eqref{eq:s0cases} and
puts the gate at $m{=}0$ on the first step. In the second case (e.g.\
\emph{init-only} or \emph{ref-only}) the gap is nonzero, so $m_0\neq 0$ and
the step-0 gradient is already off-center.

\paragraph{Gradient.} First we differentiate $m$ itself. Since
$m=\beta(h_\phi-h_{\text{ref}})$ and the reference is \emph{frozen}
($h_{\text{ref}}$ does not depend on $\phi$, so $\nabla_\phi
h_{\text{ref}}=0$), only the policy term survives:
\begin{equation}
\label{eq:grad_s}
\begin{aligned}
\nabla_\phi m \;=\; \beta\,\nabla_\phi h_\phi
\;=\; \beta\big[&\nabla_\phi\log\pi_\phi(y_w\mid x) \\
              &{}- \nabla_\phi\log\pi_\phi(y_l\mid x)\big].
\end{aligned}
\end{equation}
The reference has already dropped out of the direction here, because the
gradient of a frozen quantity is zero. Now using
$\tfrac{d}{du}\log\sigma(u)=\sigma(-u)$ and the chain rule on
$\mathcal{L}_{\text{DPO}}=-\log\sigma(m)$,
\begin{equation}
\label{eq:grad}
\begin{split}
\nabla_\phi \mathcal{L}_{\text{DPO}}
&= -\,\sigma(-m)\,\nabla_\phi m \\
&= -\,\sigma(-m)\,\beta\,
   \big[\nabla_\phi\log\pi_\phi(y_w\mid x) \\
&\qquad\qquad\quad
        - \nabla_\phi\log\pi_\phi(y_l\mid x)\big],
\end{split}
\end{equation}
substituting \eqref{eq:grad_s} in the last line. Expanding $m$ inside the
gate, the full update reads
\begin{equation}
\label{eq:grad_expanded}
\nabla_\phi \mathcal{L}_{\text{DPO}}
= -\,\underbrace{\sigma\!\big(-\beta(h_\phi-h_{\text{ref}})\big)}_{\text{gate: the only place }h_{\text{ref}}\text{ appears}}\,
  \beta\,\nabla_\phi h_\phi .
\end{equation}
The direction $\nabla_\phi h_\phi=\nabla_\phi\log\pi_\phi(y_w\mid x)-
\nabla_\phi\log\pi_\phi(y_l\mid x)$ is the supervised-style move (push up the
chosen, push down the rejected) and depends on the \emph{policy} only;
$h_{\text{ref}}$ appears nowhere except inside the gate. So, \emph{holding the
initialization fixed}, the reference acts only on the step \emph{size}, not
on the step \emph{direction}. This is a statement about how $h_{\text{ref}}$
enters, not about \method{} as a whole: changing $\alpha$ also moves the
initialization (where $\phi{=}0$ sits), so it can change $\nabla_\phi h_\phi$
and hence the effective direction of adaptation. This is exactly the
separate lever Table~\ref{tab:ref_vs_init} isolates, and the one we argue
carries the gain.

\paragraph{Hessian.} Differentiating \eqref{eq:grad} once more, with
$\sigma'(u)=\sigma(u)(1-\sigma(u))$, the symmetry
$\sigma(-m)(1-\sigma(-m))=\sigma(m)(1-\sigma(m))$, and writing
$g \!=\! \nabla_\phi m \!=\! \beta[\nabla_\phi\log\pi_\phi(y_w)-\nabla_\phi\log\pi_\phi(y_l)]$
for the per-pair preference-contrast direction,
\begin{align}
\label{eq:hess}
\nabla^2_\phi \mathcal{L}_{\text{DPO}}
&= \underbrace{\sigma(m)\big(1-\sigma(m)\big)}_{\text{concentration factor}}\,
   g\,g^\top
 \;-\; \sigma(-m)\,\beta\,\nabla^2_\phi\!\big[h_\phi\big].
\end{align}
The Hessian has two terms, and they play very different roles.

\emph{The first term is the one we care about.} It has the form
$\sigma(m)(1-\sigma(m))\,g\,g^\top$, the \emph{outer-product curvature term}.
Being a rank-one outer product $g\,g^\top$,
it has no component in any direction but $g$: it shows that the
\emph{curvature} this term contributes is concentrated along the
preference-contrast direction $g$, the user-vs-generic direction. (This is a statement about
curvature, i.e.\ second-order sensitivity. The first-order step
itself is $-\sigma(-m)\beta\nabla_\phi h_\phi$.) The
\emph{concentration factor} $\sigma(m)(1-\sigma(m))$ sets \emph{how strong}
this curvature is. It is largest at $m{=}0$ (where it equals
$\tfrac14$) and falls to $0$ as $m$ moves away from $0$ in either
direction. So the curvature along $g$ is sharpest while $m$ is near $0$ and
vanishes once $m$ has moved away.

\emph{The second term does not distinguish references.} The second term,
$\nabla^2_\phi h_\phi=\nabla^2_\phi\!\log\pi_\phi(y_w)-\nabla^2_\phi\!\log\pi_\phi(y_l)$,
is the curvature of the model's own log-probabilities: how
$\log\pi_\phi(y_w)$ and $\log\pi_\phi(y_l)$ bend as functions of the
parameters $\phi$. Unlike the first term, which the preference (sigmoid)
structure builds along $g$, this term comes purely from the network's
parameterization and would appear under \emph{any} loss on $\log\pi_\phi$.
We do not drop this term, and we do not claim it is small or
that it vanishes (as $m\!\to\!-\infty$ its prefactor $\sigma(-m)\!\to\!1$, so
it stays present). It does not affect our argument because
$\nabla^2_\phi h_\phi$ depends on the policy alone, so the reference enters
it only through the positive scalar $\sigma(-m)$, which rescales the term
without changing its structure. So whether or not the second term is there,
and whatever its own directional structure, it cannot change \emph{which}
reference keeps the per-user direction.

\paragraph{Two scalars not to confuse.} The argument turns on keeping apart
two scalars. The first is the \emph{DPO training margin}
$m=\beta(h_\phi-h_{\text{ref}})$, which scales the update. It is $0$ at
step~0 for \emph{every} reference (init~$=$~ref makes $h_\phi-h_{\text{ref}}$
cancel), so all variants start at the gate $\sigma(-m){=}\tfrac12$, the open
center, with no dead zone. The second is the \emph{base reward gap}
$g_0=\beta[\log\pi_{\mathrm{base}}(y_w\mid x)-\log\pi_{\mathrm{base}}(y_{\mathrm{neg}}\mid x)]$,
the base model's log-likelihood difference between the authentic and the
generic response ($y_l$ above, written $y_{\mathrm{neg}}$ here to match the
main text; Figure~\ref{fig:neg_saturation}). It is defined on the base
model because at step~0 the plain-DPO reference \emph{is} the base
($\pi_{\text{ref}}{=}\pi_{\mathrm{base}}$), so the base's ranking is the
reference's ranking. Writing it on the base makes it a fixed property of the
starting model, the same for every reference choice rather than something
that moves with $\alpha$. It is therefore \emph{not} the step-0 value of $m$.
The Authenticity Gap is the statement $g_0\!<\!0$: the base model, and hence
the plain-DPO reference, scores generic text \emph{above} the user's own
(the base model disbelieving the user, as in our title).

\begin{table*}[t]
\centering
\small
\setlength{\tabcolsep}{4pt}
\begin{tabular}{@{}ll cc cc cc@{}}
\toprule
& & \multicolumn{2}{c}{Direct checkpoint} & \multicolumn{2}{c}{Soup-initialized adapter}
  & \multicolumn{2}{c}{$\Delta$ = \method{} $-$ control [95\% CI]} \\
\cmidrule(lr){3-4}\cmidrule(lr){5-6}\cmidrule(l){7-8}
Task & Metric & Soup & Pooled SFT & WS-SFT & \method{} & vs.\ WS-SFT & vs.\ soup \\
\midrule
Abstract & R-L & \textbf{.209} & .189 & .202 & \textbf{.213} & $+.0110^{\star}$ [$+.0068$, $+.0153$] & $+.0039$ [$-.0000$, $+.0078$] \\
         & MET & \textbf{.268} & .223 & .248 & \textbf{.274} & $+.0261^{\star}$ [$+.0200$, $+.0322$] & $+.0057^{\star}$ [$+.0001$, $+.0113$] \\
\addlinespace[2pt]
Topic    & R-L & \textbf{.138} & .120 & .137 & \textbf{.139} & $+.0018$ [$-.0011$, $+.0046$] & $+.0005$ [$-.0009$, $+.0019$] \\
         & MET & \textbf{.182} & .106 & .169 & \textbf{.184} & $+.0144^{\star}$ [$+.0088$, $+.0204$] & $+.0016$ [$-.0009$, $+.0041$] \\
\addlinespace[2pt]
Review   & R-L & \textbf{.155} & .148 & \textbf{.162} & .157 & $-.0051^{\star}$ [$-.0079$, $-.0023$] & $+.0014$ [$-.0003$, $+.0030$] \\
         & MET & \textbf{.176} & .140 & .175 & \textbf{.180} & $+.0052^{\star}$ [$+.0009$, $+.0096$] & $+.0042^{\star}$ [$+.0017$, $+.0070$] \\
\bottomrule
\end{tabular}
\setcounter{table}{14}%
\caption{Matched controls on LongLaMP (Llama-2-7B-chat, $N_{\text{eval}}{=}200$,
seed 42). Direct checkpoints generate without a per-user adapter. WS-SFT and
\method{} train one from the same soup ($\alpha{=}0.25$). Bold marks the higher
score within each pair. $\Delta$ is \method{} minus each control with a
user-level paired bootstrap 95\% CI. $\star$ = CI excludes 0.}
\label{tab:matched-longlamp-controls}
\end{table*}
\setcounter{table}{12}%

\paragraph{Why the base reference fails: a bad start with an open gate.}
At step~0 every reference sits at $m{=}0$, where the concentration factor
$\sigma(m)(1-\sigma(m))$ is at its largest. So every method starts with full
learning strength. None is stuck or frozen at the first step. They differ in
the model that step is taken from. The gradient always raises $h_\phi$ and
always promotes $y_w$ relative to $y_l$. The loss does not care which side of
the ratio moves. With the base reference ($g_0\!<\!0$) the starting model
piles its probability on the generic response. We hypothesize that the margin
then grows most cheaply by pushing that mass down, rather than by raising the
user's own text. The algebra above does not prove this, but our measurements
are consistent with it (Table~\ref{tab:ba_delta}): on four of six tasks the
generic response falls faster per token than the user's own rises, and on
LaMP-5 the user's own text ends less likely than it began. Under the
base reference the update is also less user-directed
(panel b of Fig.~\ref{fig:failure_modes}) and leaves the productive band (where
the concentration factor is large) first,
with the margin rising fastest yet test quality worst
(Fig.~\ref{fig:traces_full} and Fig.~\ref{fig:sigma_curvature}).
The soup reference starts the adapter from a model that already rates the
user's text far higher. Training barely moves that head start and the user's
text ends $0.16$ to $1.93$ per token more likely than under plain DPO
(Table~\ref{tab:ba_end}). Table~\ref{tab:ref_vs_init} attributes more of
the gain to this initialization role than to the reference role. The opposite endpoint
($\alpha{=}1$) keeps the concentration factor high longest
(panel a of Fig.~\ref{fig:failure_modes}) but spends it pulling every user
toward similar text (Appendix~\ref{app:diversity}). So the two
standard references fail for opposite reasons, and an interior $\alpha$
avoids both.

\paragraph{Corollary: easy negatives add nothing.} The same mechanism explains
why adding more or more-diverse \emph{negatives} does not help unless
they sit near the decision boundary. A rejected $y_l$ with $|g_0|$ far from
$0$ drives $m$ into a tail within the first few steps, where the
concentration factor $\sigma(m)(1-\sigma(m))\!\approx\!0$, so
that pair stops contributing regardless of how many you stack. This covers
generic text the base ranks above the user ($g_0\!\ll\!0$) and off-topic
text the policy already beats ($g_0\!\gg\!0$).
Figure~\ref{fig:neg_saturation} shows every candidate negative we tried (a
generic generation, or another user's response as a hard negative) has
$|g_0|\!\gg\!0$, so none sits near the boundary. This is a statement about
$g_0$, a base-model property. The step-0 margin $m$ is zero
for all of them.

\section{Held-Out Selection of $\alpha$}
\label{app:alpha_heldout}

The main text recommends a fixed interior $\alpha{=}0.25$ as a task-agnostic
default. Here we test whether tuning $\alpha$ on a small held-out slice
improves on that, using the primary base.
For each task we pick $\hat\alpha$ by mean ROUGE-L over the \emph{first 50
users} of the seed-42 cohort, among the four
$\alpha\!\in\!\{0,0.25,0.5,1\}$ evaluated at full $N_{\text{eval}}{=}200$.
We then score that pick on the \emph{remaining 150 users}, disjoint from the
selection slice (Table~\ref{tab:alpha_heldout}).

\begin{table}[h]
\centering
\small
\setlength{\tabcolsep}{4pt}
\begin{tabular}{lccccc}
\toprule
& & \multicolumn{3}{c}{test-150 ROUGE-L} & \\
\cmidrule(lr){3-5}
Task & $\hat\alpha_{50}$ & picked & fixed $.25$ & oracle & $\alpha^\star_{150}$ \\
\midrule
LaMP-4            & $0.5$  & .100 & .101 & .108 & $1$ \\
LaMP-5            & $0.25$ & .269 & .269 & .269 & $0.25$ \\
LaMP-7            & $0.5$  & .337$^\star$ & .315 & .337 & $0.5$ \\
LongLaMP-abstract & $0.25$ & .213 & .213 & .213 & $0.25$ \\
LongLaMP-topic    & $0.25$ & .136 & .136 & .136 & $0.25$ \\
LongLaMP-review   & $0.5$  & .159 & .156 & .159 & $0.5$ \\
\bottomrule
\end{tabular}
\caption{Held-out $\alpha$ selection: $\hat\alpha_{50}$ is picked by
ROUGE-L on the first 50 users. Scores are on the disjoint remaining 150.
$^\star$ = picked vs.\ fixed $0.25$, 95\% CI excludes 0 (user-level paired
bootstrap, B$=$10{,}000). $\alpha^\star_{150}$ is the test-150 oracle.}
\label{tab:alpha_heldout}
\end{table}

Three outcomes. First, the 50-user slice picks an \emph{interior} $\alpha$
($0.25$ or $0.5$) on all six tasks, never an endpoint. Second, the pick
coincides with the 150-user oracle on five of six tasks (zero regret). The
exception is LaMP-4, where SFT dominates the DPO family and the
$\alpha$-curve is flat. On that task the pick is statistically
indistinguishable from fixed $\alpha{=}0.25$ ($\Delta{=}{-}.001$, 95\% CI
$[-.012,+.010]$). Third, tuning never significantly loses to the fixed
task-agnostic $\alpha{=}0.25$, and it significantly gains on LaMP-7
($+.021$, $[+.013,+.029]$). The fixed-$\alpha$ headline is therefore a
conservative lower bound. Two scope notes: the candidate set is restricted
to the four $\alpha$ values with full-cohort predictions, and selection uses
ROUGE-L only.

\section{Additional Preference Objectives}
\label{app:objectives}

Several methods change the DPO loss to counter the failure mode we
study. We test four of them on the three LongLaMP tasks:
DPOP~\citep{pal2024smaug} at $\lambda\in\{5,50\}$,
SPPO~\citep{wu2025sppo}, APO-zero~\citep{doosterlinck2025apo}, and
RPO~\citep{pang2024rpo}. RPO adds a negative log-likelihood term on the
chosen response with weight 1. In all four, the base model
is both the initialization and the reference. We use the same 200 evaluation
users and training hyperparameters as plain DPO. None consistently improves on plain DPO
(Table~\ref{tab:longlamp-preference-objectives}). \method{} has the highest
score in five of six columns. The exception is Abstract METEOR, where DPOP
($\lambda{=}5$) leads by $.003$.

\begin{table}[h]
\centering
\small
\setlength{\tabcolsep}{4pt}
\begin{tabular}{@{}lcccccc@{}}
\toprule
& \multicolumn{2}{c}{Abstract} & \multicolumn{2}{c}{Topic} & \multicolumn{2}{c}{Review} \\
\cmidrule(lr){2-3}\cmidrule(lr){4-5}\cmidrule(l){6-7}
Method & R-L & MET & R-L & MET & R-L & MET \\
\midrule
DPO                       & .204 & .275 & .132 & .173 & .155 & .176 \\
DPOP ($\lambda{=}50$)     & .206 & .274 & .133 & .170 & .153 & .176 \\
DPOP ($\lambda{=}5$)      & .204 & \textbf{.277} & .133 & .169 & .153 & .176 \\
SPPO                      & .202 & .267 & .133 & .170 & .151 & .176 \\
APO-zero                  & .202 & .273 & .132 & .172 & .153 & .176 \\
RPO (NLL weight 1)        & .209 & .270 & .133 & .170 & .152 & .174 \\
\midrule
\method{} $\alpha{=}0.25$ & \textbf{.213} & .274 & \textbf{.139} & \textbf{.184} & \textbf{.157} & \textbf{.180} \\
\bottomrule
\end{tabular}
\caption{Preference objectives on LongLaMP (Llama-2-7B-chat, 200 evaluation
users per task). R-L and MET denote ROUGE-L and METEOR. Bold marks the highest mean in each column.}
\label{tab:longlamp-preference-objectives}
\end{table}

\section{Matched Controls on LongLaMP}
\label{app:matched}

Table~\ref{tab:ref_vs_init} shows that most of \method{}'s gain comes from
starting at the soup checkpoint. Here we test what the per-user DPO step adds on
top of that start. Table~\ref{tab:matched-longlamp-controls} compares four
models. Two are direct checkpoints that generate without a per-user adapter: the
soup $\thetasoup$ ($\alpha{=}0.25$) and the pooled SFT model $\thetas$. Two are
per-user adapters trained from the same soup: per-user SFT (WS-SFT) and per-user
DPO (\method{}). All four use the same 200 evaluation users (seed 42), and every
difference is paired over users with a bootstrap ($B{=}10{,}000$).
At matched initialization, \method{} significantly beats WS-SFT on four of six
task--metric cells.
\method{} is never significantly below the soup checkpoint and is significantly
above it in METEOR on LongLaMP-abstract and LongLaMP-review.

\end{document}